\documentclass[10pt,twocolumn,letterpaper]{article}
\usepackage[pagenumbers]{cvpr}
\usepackage{cuted} %< for strip environment

\usepackage{currfile} %< for \currfilebase macro

\usepackage{caption} %< for "\captionof" commands (teaser)
\usepackage[T1]{fontenc}
\usepackage{graphicx,amsmath,amssymb,amsthm}
\usepackage{booktabs,multirow,array}
\usepackage{microtype}
\usepackage{enumitem}
\usepackage{placeins}
\usepackage{balance}
\definecolor{cvprblue}{rgb}{0.21,0.49,0.74}
\usepackage[pagebackref,breaklinks,colorlinks,allcolors=cvprblue]{hyperref}
\newcommand{\R}{\mathbb{R}}

\newcommand{\up}{\ensuremath{\uparrow}}
\newcommand{\down}{\ensuremath{\downarrow}}
\DeclareMathOperator{\RMS}{RMS}

\newtheorem{proposition}{Proposition}

\title{Spatiotemporal Responses Guide Diffusion Transformer Editing}
\author{Muyang Zhang\textsuperscript{1,2}\quad
Yifan Zhang\textsuperscript{2}\quad
Fanfan Ji\textsuperscript{1}\quad
Jian Cheng\textsuperscript{2}\quad
Xiaotong Yuan\textsuperscript{1}\\[0.4em]
\normalsize\textsuperscript{1}School of Intelligence Science and Technology, Nanjing University\\
\normalsize\textsuperscript{2}Institute of Automation, Chinese Academy of Sciences}
\hypersetup{pdftitle={Spatiotemporal Responses Guide Diffusion Transformer Editing},pdfauthor={Muyang Zhang, Yifan Zhang, Fanfan Ji, Jian Cheng, Xiaotong Yuan}}
\begin{document}

\maketitle
\begin{abstract}
Diffusion transformers index their hidden tokens by space and video time, and correspondence methods can locate a subject inside them. Locating a subject, however, does not tell an editor how strongly, in which direction, or with what spatial spread a hidden write will change the generated video. This gap is measurable: a direct-head observer predicts the direction of a write with cosine 0.993 yet misses its magnitude with relative error 0.81, pooled observations cancel signed regional effects, and responses cached at one denoising state fail at another. We introduce ST-Lens, which measures the signed, coordinate-resolved downstream response of candidate writes through the frozen network, and response-coupled residual editing (RCRE), which fits a requested change under a hidden-state budget and verifies each finite write before sampling continues. On 768 held-out image-DiT writes, ST-Lens reduces response-prediction error by 37.15\% relative to frozen-path observation. Through complete Wan rollouts, measured responses reduce motion-target error from 0.264 to 0.024 px/s. On the full DAVIS editing benchmark, ST-Lens reaches 81.12\% joint position-motion accuracy and leads all six reported metrics. A seven-scene extension reaches 93.36\% joint accuracy and 0.7513 foreground SSIM. Ablations show that coordinate preservation, current-state measurement, feature-derived supports, and the measured hidden writes each contribute to these gains.
\end{abstract}

\begin{figure}[t]
\centering\includegraphics[width=\linewidth]{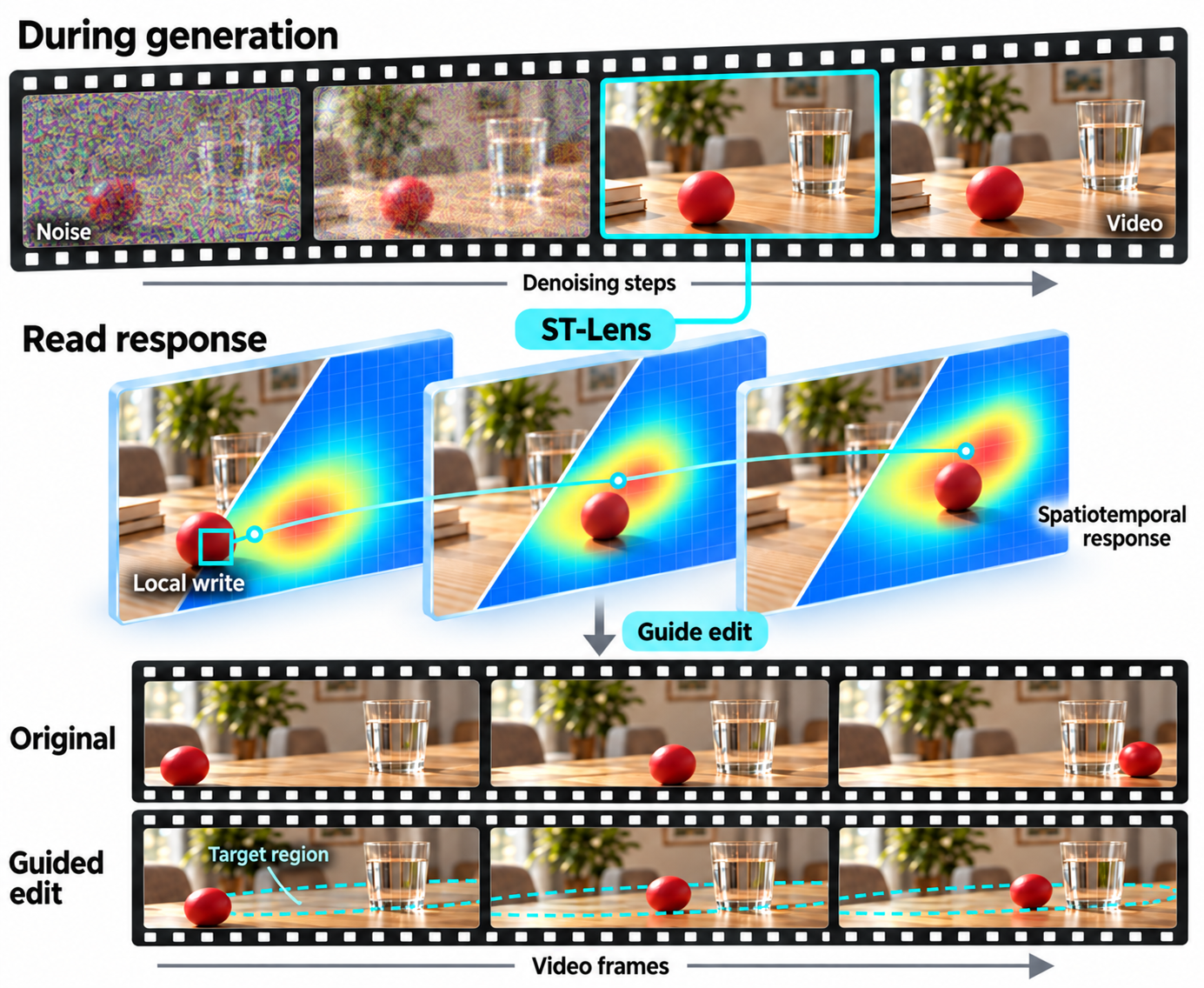}
\caption{\textbf{From an internal write to a video edit.} ST-Lens measures where a residual intervention propagates and how its signed effects combine. A controller uses those responses to guide an edit. Denoising steps and video frames index separate axes. The original artwork is a conceptual illustration. Experimental panels below show recorded model outputs.}
\label{fig:teaser}
\end{figure}
\section{Introduction}
\label{sec:intro}
A video editor should place an object at a requested position and change its motion by a specified amount. Diffusion transformers expose internal tokens indexed by space and video time~\cite{dit,wan}, making their hidden states attractive sites for such control. A hidden-state modification, however, passes through many attention blocks and later sampling updates before it becomes visible. What the editor needs is the output change that a modification produces, including its sign, magnitude, and spatial extent.

\paragraph{Motivation: localization is not control.}
Correspondence methods answer \emph{where} the subject is. DiffTrack reads temporal matches from video representations~\cite{difftrack}, DiTFlow extracts attention motion flow~\cite{ditflow}, and HALO selects motion and structural heads~\cite{halo}. These signals choose a location or a candidate direction. They do not determine \emph{how much} a write at that location will move the output, or what else it will change. We identify four concrete gaps between localization and control, each measured in Sec.~\ref{sec:experiments}.
\begin{itemize}[leftmargin=*,itemsep=1pt,topsep=2pt]
\item \textbf{Gain.} A direct-head observer predicts the direction of a write with cosine 0.993, yet its magnitude has relative error 0.81. A correct direction with the wrong gain overshoots or undershoots the request.
\item \textbf{Sign.} Pooling over space or time retains only $4.5\times10^{-5}$ of a paired-sign write's response energy. Opposite regional effects cancel, so a pooled measurement cannot select a region-specific action.
\item \textbf{State.} A response cached at one denoising state has relative error 0.94 at a new state, against 0.07 for a fresh measurement.
\item \textbf{Coupling.} A direction meant for rightward motion also changes vertical motion. Ignoring this cross-axis action leaves a target error of 0.264 px/s, more than ten times that of a coupled fit.
\end{itemize}
A calibrated editor therefore has to measure what each proposed write actually does, at the current state, in output coordinates, and together with the other writes it will be combined with.

\paragraph{Approach.}
ST-Lens models this relation as a signed spatiotemporal response. Small probes measure the action of candidate writes through the frozen remainder of the network, and the measured columns keep their output coordinates so that regional queries and cross-column overlap remain available. Response-coupled residual editing (RCRE) uses these columns to fit a requested output change under a hidden-state budget, then checks the resulting finite intervention through the actual network before sampling continues. The same principle extends to complete sampling rollouts. Each gap above thus maps to a design choice: calibrated columns address gain, coordinate retention addresses sign, current-state refresh addresses state, and the joint fit addresses coupling.

On the full DAVIS editing benchmark~\cite{davis}, ST-Lens reaches 81.12\% joint position-motion accuracy, compared with 22.22\% for HALO+DIFT, and leads all six metrics. Commands up to 144 pixels execute with the same controller.

\paragraph{Contributions.}
\begin{itemize}[leftmargin=*,itemsep=1pt,topsep=2pt]
\item We show that internal localization and calibrated control are distinct problems, and quantify the gain, sign, state, and coupling gaps that separate them.
\item We introduce ST-Lens, a coordinate-resolved signed response model for hidden writes in frozen diffusion transformers, and RCRE, a budgeted and verified editor built on it.
\item We demonstrate held-out response prediction, calibrated motion control through complete rollouts, and reference-conditioned video editing that leads all compared methods, supported by matched component ablations.
\end{itemize}

\section{Related work}
\label{sec:related}
\paragraph{Reading correspondence and motion.}
Diffusion features support semantic correspondence~\cite{dift}, and DiffTrack extracts temporal matches from video DiTs~\cite{difftrack}. DiTFlow uses attention motion flow for reference-motion transfer~\cite{ditflow}, and HALO combines motion-head selection with semantic and structural information~\cite{halo}. These approaches answer where an object is and how it moves. ST-Lens uses such correspondence only to define candidate supports. Its prediction target is the downstream effect of a write, including the gain and cross-component action needed to select its strength.

\paragraph{Internal representations and causal interventions.}
The Diffusion Steering Lens decodes intermediate vision-transformer representations by steering a diffusion decoder and analyzes them with path patching~\cite{dsl}. The Invisible Hand of Physics shows that video generators can encode physical information that is decodable without being functionally used, and studies block-level intervention sensitivity~\cite{invisiblephysics}. This distinction between decodability and functional influence is central to our motivation. ST-Lens measures the functional influence directly, tests it on held-out coefficients, and uses it to fit a requested motion change.

\paragraph{Local geometry for editing.}
Pullback geometry characterizes control directions in diffusion latent spaces~\cite{pullback}. LOCO Edit uses local low-rank Jacobian structure~\cite{loco}, joint and individual component analysis supports local edits~\cite{localdiff}, and GeoEdit estimates tangent frames from perturbed samples~\cite{geoedit}. DART applies response-aware reparameterization to few-step video-model adaptation~\cite{dart}. These works operate on image latents or model weights. ST-Lens measures local responses of spatially and temporally indexed hidden writes in a frozen video DiT, keeps their signed overlap in the fit, and verifies the finite perturbation under a shared budget.

\paragraph{Motion interfaces and evaluation.}
FlowDirector steers video editing with source and target text through an inversion-free flow~\cite{flowdirector}. Motion Prompting accepts trajectories~\cite{motionprompting}, Go-with-the-Flow conveys motion through warped noise~\cite{gowithflow}, and Frame Guidance supplies frame-level objectives~\cite{frameguidance}. These interfaces specify the desired motion, while ST-Lens specifies how a frozen model's hidden state must change to realize it. Broader quality benchmarks such as VBench~\cite{vbench} complement our response-to-edit evaluation.

\section{Spatiotemporal response-guided editing}
\label{sec:method}
\begin{figure*}[t]
\centering\includegraphics[width=\textwidth]{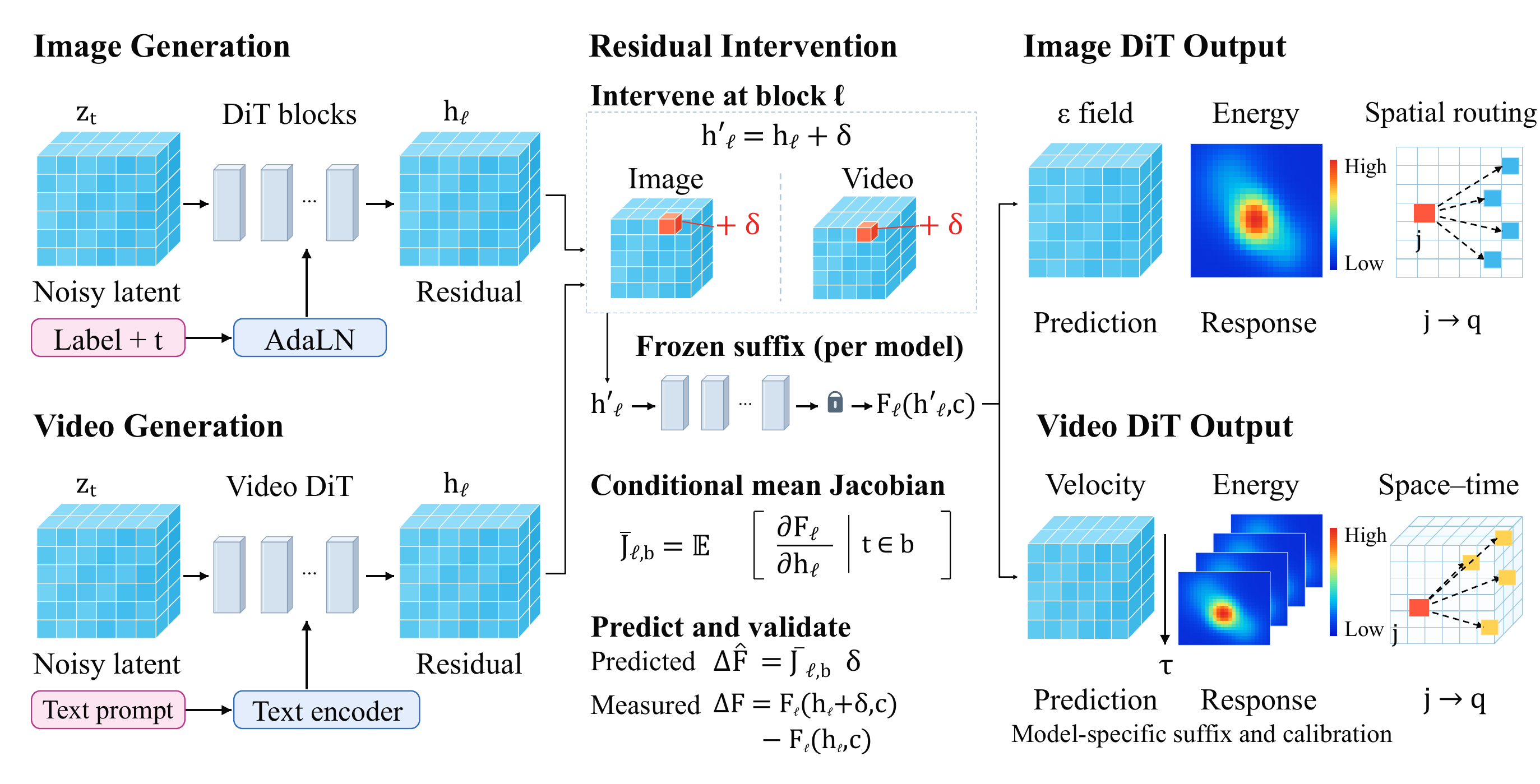}
\caption{\textbf{ST-Lens measures the action of a hidden write.} The original overview shows model-specific frozen suffixes and native output grids. Calibration and current-state probes estimate signed response columns. RCRE uses these columns to fit a requested change and verifies the actual finite write before sampling continues. Spatial position and video time index the response, while block and denoising state index the measurement context.}
\label{fig:overview}
\end{figure*}

A candidate write is a change to an internal activation. ST-Lens measures the output response to that change before a controller chooses its strength. Figure~\ref{fig:overview} shows the frozen computation through which the effect is evaluated. The method follows the motivation of Sec.~\ref{sec:intro}: correspondence selects \emph{where} to write, signed coordinate-resolved responses measured at the current state predict \emph{what} the write does, closing the gain, sign, and state gaps, and a coupled constrained fit chooses \emph{how much} to write, closing the coupling gap.

\subsection{Localize and define candidate writes}
At block $\ell$ and denoising state $t$, let $h\in\R^{ND}$ be the hidden residual, with tokens indexed by video time $\tau$ and spatial position $(p_x,p_y)$. A dictionary $D=[d_1,\ldots,d_K]$ specifies candidate writes, and coefficients $b$ produce $\delta=Db$. The reference editor partitions an inverse-head proposal across spatial and temporal supports. The motion-calibration test uses donor differences that propose direction and speed changes. Each dictionary is fixed within its matched comparison.

For object localization, a first-frame query $q$ selects content and rotary-position query-key scores. With $Z$ denoting per-frame spatial standardization, define
\begin{align}
C_q&=Z\!\left(\tfrac12[Z(Q_qK^\top)+Z(Q_q^R(K^R)^\top)]\right),\nonumber\\
S_q&=\tfrac12 C_q+\tfrac12 Z(\log\max(E_q,10^{-30})).
\label{eq:readout}
\end{align}
Here $E_q$ is the measured energy of a query-local intervention response. Quadratic peak refinement and a shared first-frame offset yield trajectories. The reference editor propagates up to 24 seeds from a supplied first-frame mask using $C_q$, retaining the supplied foreground token count at each latent time. Foreground/background crossed with three temporal intervals gives six supports. The full readout benchmark uses $S_q$.

\subsection{Measure signed downstream responses}
Let $F_x$ be the remaining transformer blocks and output head at fixed latent, timestep, and conditioning $x$. The measured effect of a write is
\begin{equation}
\Delta F_x(\delta)=F_x(h+\delta)-F_x(h).
\label{eq:response}
\end{equation}
Wan predicts a flow-matching velocity tensor. This native sampling field has video-time, spatial, and channel coordinates. Image DiT experiments use their native epsilon field. We preserve these coordinates when measuring directional columns
\begin{equation}
L_{x,k}=\frac{F_x(h+s d_k)-F_x(h)}{s}.
\label{eq:probe}
\end{equation}
For a shared dictionary and compatible output coordinates, mean calibration supplies $G=\mathbb E_x[J_xD]$. A diagonal refresh mask $M_x$ assembles
\begin{equation}
\widehat A_x=G+(L_x-G)M_x,\qquad
\widehat{\Delta F}_x=\widehat A_xb.
\label{eq:assembly}
\end{equation}
The mean minimizes context-independent squared prediction error. A one on the diagonal of $M_x$ replaces a cached column with a measurement at the current state. Because cached columns fail at new denoising states, the decoded reference editor measures every column, so $M_x=I$.

For a regional selector $P_\Omega$, response energy contains cross-column terms,
\begin{equation}
\|P_\Omega Ab\|^2=\sum_i b_i^2\|P_\Omega a_i\|^2
+2\sum_{i<j}b_i b_j\langle P_\Omega a_i,P_\Omega a_j\rangle.
\label{eq:coupling}
\end{equation}
These terms describe reinforcement or cancellation even for a linear suffix. Finite-write nonadditivity is tested separately. Spatial or temporal pooling can also remove a desired regional contrast, which is why ST-Lens keeps output coordinates. A pooled observation $PA$ identifies $q^\top A$ for every $A$ exactly when $q\in\operatorname{range}(P^\top)$. The supplementary material proves this condition and bounds finite-write prediction error.

\subsection{Response-coupled residual editing}
For requested native-output change $r$, RCRE solves
\begin{equation}
\begin{split}
\min_{0\le b_k\le2}\;&\|A_xb-r\|^2+\lambda\|b\|^2\\
\text{s.t.}\;&\RMS(Db)\le\rho\RMS(h).
\end{split}
\label{eq:rcre}
\end{equation}
The matrix $A_x^\top A_x$ records how the output effects of different writes overlap. Its cross terms enter the joint fit, so a write that also moves the subject along an unintended axis is compensated by the others. Disjoint supports make the write-energy constraint diagonal in $b$. Scalar fitting ties the coefficients while preserving response interactions. Gram-diagonal fitting removes their off-diagonal terms. Shuffled fitting changes response-to-proposal association.

The controller evaluates the fitted write and its half-scale version through the actual suffix, retaining the current accepted write as a candidate. Accepted native target error therefore cannot increase at that fixed state, up to numerical tolerance. A second round updates the proposal within the same total cap. Complete rollouts measure the decoded consequence of these local decisions.

For reference-conditioned editing, let $z^\star$ encode the supplied edited clip, $c,u$ be conditional and unconditional predictions, and $v=u+w(c-u)$. A source-relative support $U$ defines
\begin{equation}
c^\star=c+\frac{\alpha}{w}U\odot\left[\frac{x_\sigma-z^\star}{\sigma}-v\right],
\qquad r=c^\star-c.
\label{eq:reference}
\end{equation}
A terminal-head pseudoinverse proposes a residual, which is partitioned into six support-specific writes at internal block 28. Their effects are measured through the suffix. The shared CFG, scheduler, and VAE produce the next state and decoded video. Implementation details appear in the supplementary material.

\subsection{Calibrate motion through complete sampling}
Let $V_x(b)$ denote a completed rollout under a fixed schedule of basis writes, and $m(V)$ its measured horizontal and vertical velocity. Four calibration rollouts estimate two columns,
\begin{equation}
\widehat B_k=\frac{m(V_x(\epsilon e_k))-m(V_x(-\epsilon e_k))}{2\epsilon}.
\label{eq:motion}
\end{equation}
The model predicts $\Delta m\approx\widehat B b$. Motion coefficients can have either sign. We fit a requested $\Delta m^\star$ with a ridge objective under $\|b\|_2\le0.5$, then evaluate the selected coefficients in a fresh complete rollout. This response includes the sampler and decoded motion observer. Native RCRE uses Eq.~\ref{eq:probe} at each state. These two measurement horizons retain separate calibration costs and error units.
 Under the coefficient budget, the signed cross-axis components of these columns determine which combination can realize a requested motion. Derivations are provided in the supplementary material.

\begin{table*}[t]
\centering\small\setlength{\tabcolsep}{4pt}
\caption{\textbf{Quantitative comparison of spatiotemporal readout.} Thirty TAP-Vid-DAVIS videos~\cite{tapvid,davis}, two noise seeds, and local Wan implementations. AP is in percent, EPE in normalized 256-coordinate units, and angle in degrees. Bold identifies the best mean in each column.}
\label{tab:readout}
\begin{tabular}{@{}lrrrrr@{}}\toprule
Method & Pos. AP\up & Joint AP\up & Vec. EPE\down & Angle\down & Speed\down\\\midrule
QK/AMF & 29.59 & 22.00 & 17.85 & 46.60 & 0.2592\\
QK/AMF + tuned decoder & 27.13 & 21.13 & 15.12 & 35.42 & 0.2304\\
HALO + DIFT & 31.89 & 23.84 & 20.04 & 47.44 & 0.2861\\
HALO heads + tuned decoder & 30.52 & 23.53 & 17.04 & 35.95 & 0.2204\\
DiffTrack + common decoder & 30.53 & 22.86 & 17.43 & 37.76 & 0.2087\\
DiffTrack + tuned decoder & 30.42 & 23.60 & 15.30 & 35.23 & 0.2137\\
\midrule
ST-Lens (ours) & \textbf{35.52} & \textbf{27.17} & \textbf{14.37} & \textbf{31.89} & \textbf{0.2086}\\
\bottomrule\end{tabular}
\end{table*}

\begin{table*}[t]
\centering\footnotesize\setlength{\tabcolsep}{3.2pt}
\caption{\textbf{Reference-conditioned video editing.} Left, full DAVIS dataset with delayed translation and foreground reversal, evaluated on A100. Right, seven-scene matched extension with shared detailed prompts, references, noise, and sampling; every completed scene enters the means. All methods receive the same reference and masks, and DiTFlow and HALO use Wan adaptations. AP and residue are percentages. Bold marks the best result in each column.}
\label{tab:editing}
\begin{minipage}[t]{.615\textwidth}\centering
\begin{tabular}{@{}lrrrrrr@{}}\toprule
\multicolumn{7}{c}{\textit{(a) Full DAVIS dataset}}\\\midrule
Method & Joint AP\up & Vec. EPE\down & Angle\down & FG SSIM\up & BG MAE\down & Residue\down\\\midrule
DiTFlow~\cite{ditflow} & 16.07 & 25.96 & 51.80 & 0.2850 & 0.028201 & 8.95\\
HALO + DIFT~\cite{halo,dift} & 22.22 & 27.25 & 41.65 & 0.3506 & 0.028382 & 5.09\\
\midrule
ST-Lens (ours) & \textbf{81.12} & \textbf{3.47} & \textbf{5.80} & \textbf{0.7522} & \textbf{0.025898} & \textbf{4.48}\\
\bottomrule\end{tabular}
\end{minipage}\hfill
\begin{minipage}[t]{.37\textwidth}\centering
\begin{tabular}{@{}lrrr@{}}\toprule
\multicolumn{4}{c}{\textit{(b) Seven-scene extension}}\\\midrule
Method & Joint AP\up & FG SSIM\up & Vec. EPE\down\\\midrule
DiTFlow & 15.35 & 0.3070 & 9.056\\
HALO + DIFT & 22.89 & 0.3614 & 8.384\\
Reference init. & 31.75 & 0.4520 & 3.172\\
Direct inverse & 91.24 & 0.7257 & 0.430\\
\midrule
ST-Lens (ours) & \textbf{93.36} & \textbf{0.7513} & \textbf{0.341}\\
\bottomrule\end{tabular}
\end{minipage}
\end{table*}

\section{Experiments}
\label{sec:experiments}
Following Sec.~\ref{sec:intro}, we test whether the measured response predicts a write's effect (gain, sign, state; Sec.~\ref{sec:fidelity}), selects coupled motion coefficients through complete sampling (Sec.~\ref{sec:motion}), improves readout (Sec.~\ref{sec:readout}), and yields better completed edits (Sec.~\ref{sec:editing}). Ablations isolate each component (Sec.~\ref{sec:ablation}).

\subsection{Evaluation protocol}
\paragraph{Backbone and matched comparisons.}
All video generators use frozen Wan2.1-T2V-1.3B~\cite{wan}. The primary editing comparison evaluates the full DAVIS video dataset~\cite{davis} on A100 with delayed translation and foreground reversal. Methods share the source, scene prompt, masks, edited reference, initial noise, and sampling settings. Videos contain 21 frames at $640\times384$, with 12 UniPC steps, initial noise 0.5, CFG 3, and seed 42. RCRE uses six directions at block 28, two fitting rounds, and a 10\% hidden-RMS cap. DiTFlow and HALO are local Wan adaptations of the published methods. Additional implementation details are provided in the supplementary material.

\paragraph{Independent evaluation.}
A fixed RGB tracker measures position and displacement independently of the internal readout, so no method is scored by its own features. Joint AP averages the fraction of pairs whose two endpoints and displacement satisfy thresholds 1, 2, 4, 8, and 16 in normalized 256-coordinate units. Missing observations remain in the denominator. Foreground SSIM measures agreement with the supplied reference. Vector error, angle error, background MAE, and source residue quantify complementary effects. Confidence intervals resample source videos, keeping requests and repeated noise seeds from each video together.

\paragraph{Scene extension and visualization.}
The seven-scene extension covers animals, articulated subjects, and vehicles; five matched methods share its detailed prompts and references, and all scenes enter every aggregate. DiffTrack CAG and FlowDirector V1 add qualitative coverage through their declared interfaces.

\begin{table}[t]
\centering\small\setlength{\tabcolsep}{3.5pt}
\caption{\textbf{Native response prediction.} Same 768 held-out finite writes on 32 DiT contexts. Cached columns are evaluated before controller selection. Bold marks the highest cosine and lowest relative error.}
\label{tab:fidelity}
\begin{tabular}{@{}lrr@{}}\toprule
Observer & Cosine\up & Rel. error\down\\\midrule
Direct head & .99303 & .81288\\
Frozen path & .99575 & .09931\\
Pooled response & .01161 & .99992\\
\midrule
ST-Lens (ours) & \textbf{.99807} & \textbf{.06241}\\
\bottomrule\end{tabular}
\end{table}

\subsection{Predicting a write before selecting it}
\label{sec:fidelity}
\paragraph{Gain.}
Across 768 held-out native writes on 32 image-DiT contexts, ST-Lens reduces relative prediction error from 0.09931 for frozen-path observation to 0.06241 (Table~\ref{tab:fidelity}). The reduction is 37.15\%, with paired 95\% interval $[34.61,39.88]$. The direct-head observer illustrates the gain gap: its cosine of 0.99303 shows a nearly correct direction, but its relative error of 0.81288 shows a badly scaled magnitude. ST-Lens reaches the highest cosine, 0.99807, together with calibrated magnitude. The tests use three dictionaries and eight axes at block 21 and $t=510$. Accurate magnitude is exactly the quantity a controller needs to choose a write strength.

\paragraph{Sign and state.}
Pooling raises relative response error to 0.99992 in Table~\ref{tab:fidelity}. A paired-sign write retains approximately $4.5\times10^{-5}$ of its full response energy after pooling, because spatially distinct positive and negative effects cancel. Coordinate retention in ST-Lens preserves this information. Across 240 Wan final-hidden conditions, cached-column error is 0.9408, while current-state central-difference error is 0.0724, a 13-fold reduction. RCRE accordingly measures active-state columns before fitting each requested change. The supplementary material gives the regional-query analysis and finite-write error bounds.

\begin{table}[t]
\centering\small\setlength{\tabcolsep}{4pt}
\caption{\textbf{Quantitative ablation of motion-response calibration.} Mean target-velocity error in px/s, eight requests per column, four shared object--seed contexts. Fixed-gain, axis-only, and full-response controllers share the write directions and coefficient cap of 0.5. The 0.5 and 1.0 columns use frozen basis and response settings. Bold marks the lowest error at each amplitude.}
\label{tab:motion}
\begin{tabular}{@{}lrrr@{}}\toprule
Requested change (px/s) & 0.5 & 1.0 & 2.0\\\midrule
Fixed coefficient & 0.268 & 0.529 & 1.037\\
Axis-only response & 0.264 & 0.446 & 1.037\\
\midrule
ST-Lens response (ours) & \textbf{0.024} & \textbf{0.171} & \textbf{0.913}\\
\bottomrule\end{tabular}
\end{table}

\subsection{Calibrating motion through complete sampling}
\label{sec:motion}
Full-rollout measurements test whether responses still guide a motion request after the sampler and decoder have acted. A rightward-moving source and two donors define candidate direction and speed writes at blocks 27 and 29. Four calibration rollouts measure their signed two-dimensional action. On twenty-four withheld coefficient tests, the measured response predicts velocity with mean error 0.06150 px/s, compared with 1.19294 for zero-change prediction, a 19-fold reduction. For a 0.5 px/s request, the full-response fit reduces target error from 0.26424 for axis-only fitting and 0.268 for a fixed coefficient to 0.02432 px/s (Table~\ref{tab:motion}). At 1.0 px/s, error falls from 0.446 to 0.171. All controllers share the basis and coefficient cap, so the improvement comes from using the measured cross-axis response. Further response plots and new-context analyses, where local calibration improves prediction in all eight new object, background, and seed combinations, are available in the supplementary material.

\subsection{Reading the subject's spatiotemporal state}
\label{sec:readout}
Table~\ref{tab:readout} compares readouts built from the same frozen Wan features. ST-Lens has the highest position and joint AP and the lowest vector, angle, and speed errors among all seven readouts. Joint AP reaches 27.17\% against 23.84\% for HALO+DIFT and 23.60\% for DiffTrack with a tuned decoder. Vector EPE falls from 15.12--20.04 for the baselines to 14.37, and angle error from at least 35.23 to 31.89 degrees. Tuned decoders do not close the gap, so the improvement comes from adding the measured response energy $E_q$ in Eq.~\ref{eq:readout} to content and position descriptors. The supplementary material shows that this transfers to TAP-Vid-RGB-Stacking, where ST-Lens improves joint AP by 14.07 points over descriptor-context DiffTrack, and that shuffling the response map in time, space, or query identity removes the gain.

\begin{figure*}[t]
\centering\includegraphics[width=.80\textwidth]{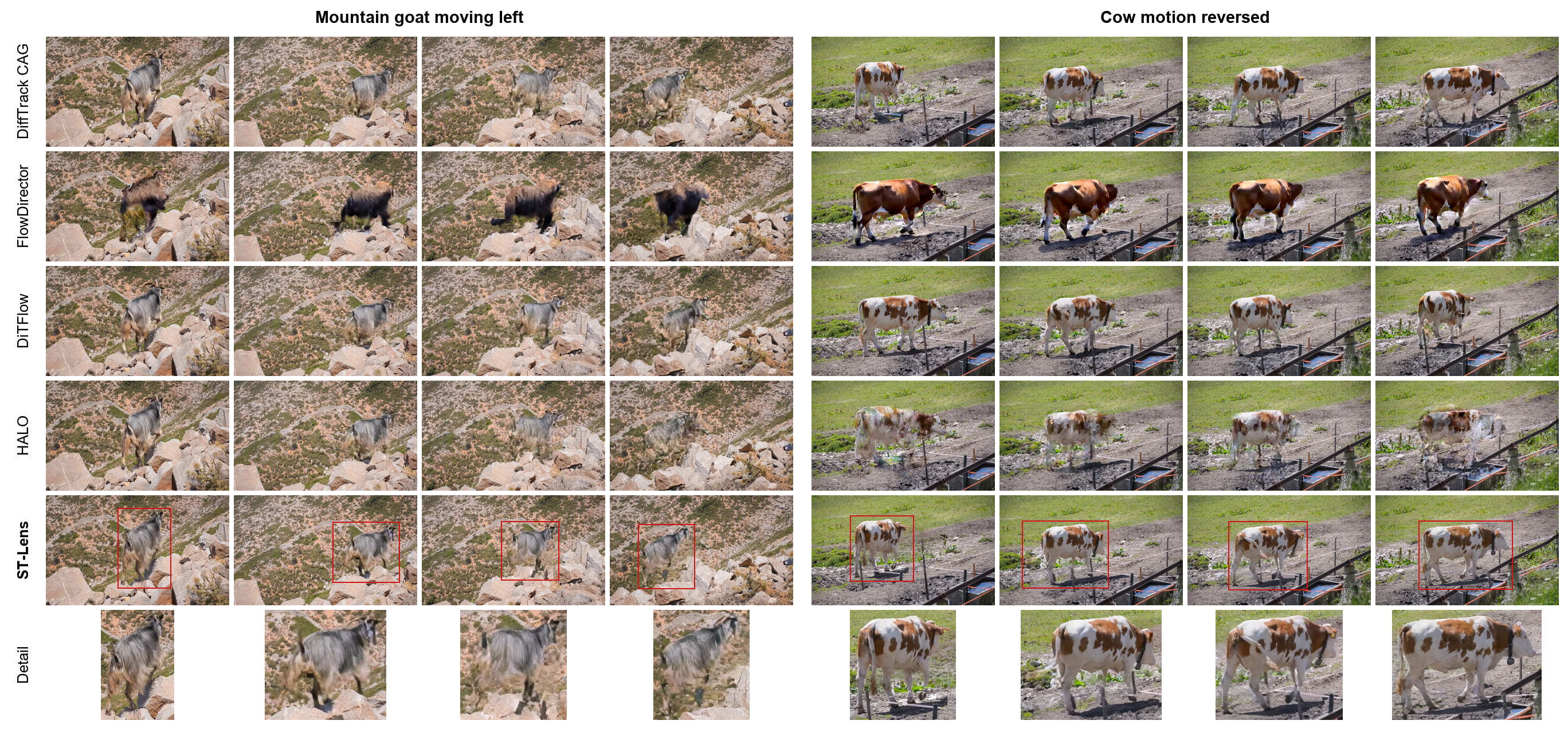}
\caption{\textbf{Subject placement and identity under spatial and temporal edits.} Mountain-goat translation and cow reversal, frames 0, 8, 12, and 20. ST-Lens preserves the goat's shaggy coat and the cow's white--brown pattern while following the requested layout and order. Red boxes and the detail row expose these structures. DiTFlow, HALO+DIFT, and ST-Lens use the shared reference, and DiffTrack CAG and FlowDirector V1 follow their declared conditioning interfaces. All use the same source frames and exterior-background restoration. Full protocols and equal-coordinate crops are provided in the supplementary material.}
\label{fig:comparison}
\end{figure*}

\subsection{Reference-conditioned video editing}
\label{sec:editing}
\paragraph{Full-dataset comparison.}
ST-Lens leads the compared methods on all six metrics in the full-dataset A100 evaluation (Table~\ref{tab:editing}a). Joint AP reaches 81.12\%, compared with 22.22\% for HALO+DIFT and 16.07\% for DiTFlow, a 3.7-fold improvement over the strongest baseline. Foreground SSIM rises from 0.3506 to 0.7522, while vector EPE and angular error fall to 3.47 and 5.80, about one seventh of the best baseline values. Background MAE of 0.025898 and residue of 4.48\% show that more accurate geometric execution is accompanied by better preservation of the surrounding scene. The baselines inject attention features that locate the subject but do not calibrate how strongly the injection moves it, which is the gap ST-Lens closes.

\paragraph{Editing across additional scenes.}
Table~\ref{tab:editing}b includes all seven completed extension scenes. ST-Lens reaches 93.36\% joint AP, 0.7513 foreground SSIM, and 0.341 vector EPE, leading the five matched configurations on all three measures. Direct inverse control, which uses the same inverse proposals but no measured response fit, reaches 91.24\%, 0.7257, and 0.430. ST-Lens improves foreground SSIM over Direct in every one of the seven scenes and reduces vector error by 21\%. A brief scene prompt gives 93.30\% joint AP and 0.7517 SSIM, so the result does not depend on detailed prompting. The complete case scores appear in the supplementary material.

\begin{figure*}[t]
\centering\includegraphics[width=.80\textwidth]{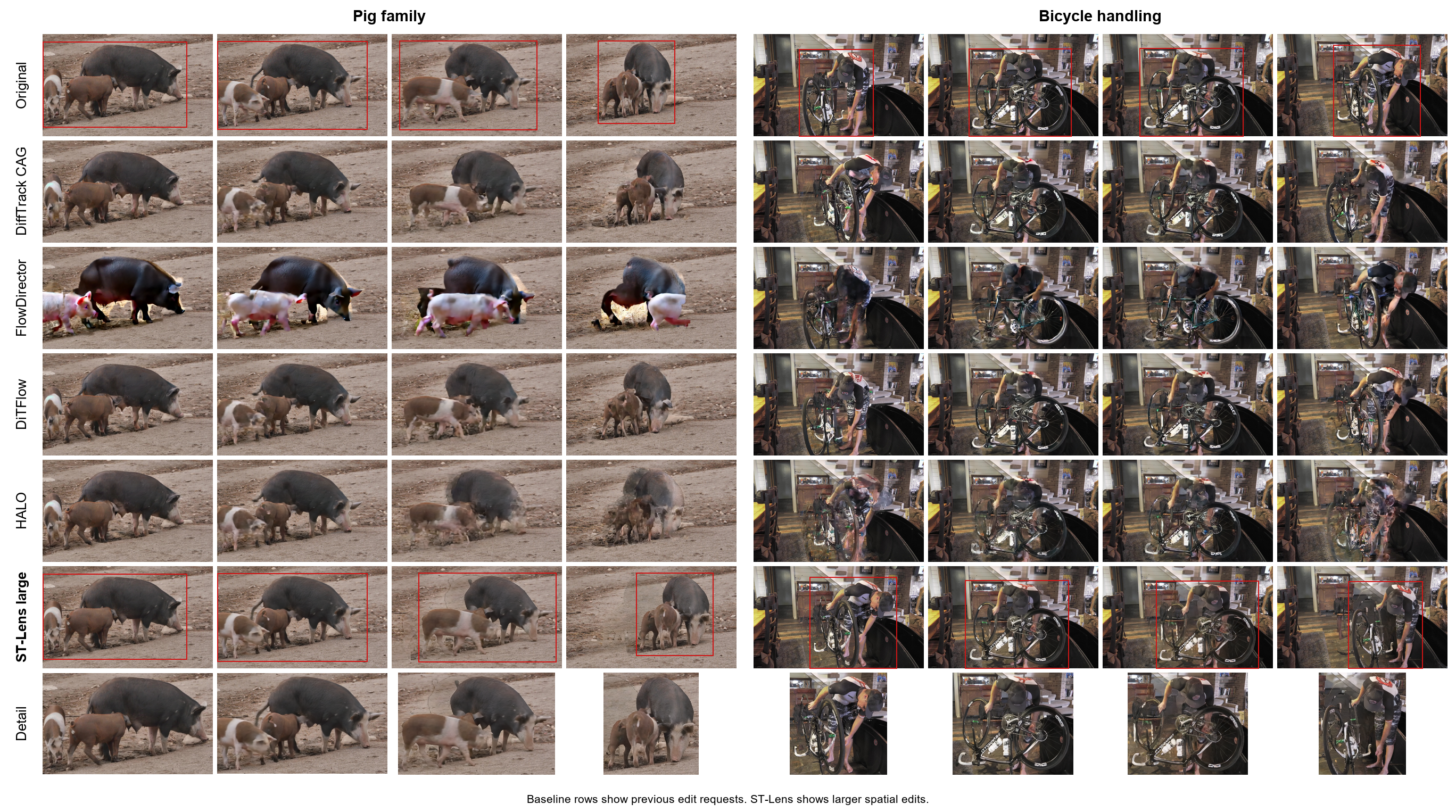}
\caption{\textbf{Larger spatial commands with the original sequence visible.} Pig-group translation reaches a requested 144 px to the right. Bicycle handling combines a 96 px rightward translation with temporal reversal. Original and ST-Lens rows expose the change in object coordinates, with red boxes marking subject details. ST-Lens rows receive the larger commands, and matched rankings use the common requests in Table~\ref{tab:editing}. This figure tests the extended control range of ST-Lens.}
\label{fig:large}
\end{figure*}

\paragraph{Geometry with identifiable subjects.}
Figure~\ref{fig:comparison} connects these scores to recognizable object structure. The translated goat retains its long coat, face, and the relation between torso and legs. FlowDirector changes the coat color and body appearance in this configuration. DiTFlow leaves a weaker spatial change, while HALO introduces less stable foreground structure. For the cow, ST-Lens retains the distinctive patch pattern as the sequence follows the reversed action. Supplementary comparisons on pigs, bicycle, paraglider, and cart show the same behavior for group structure, articulated boundaries, and rigid vehicles.

\paragraph{Increasing the requested displacement.}
Figure~\ref{fig:large} makes the control amplitude visible relative to the source sequence. The pig group moves together, and bicycle handling combines changed location with reversed temporal order. Six fresh runs use the same controller, sampling budget, and cap. Independent trusted-point matching measures terminal offsets of $(-128.2,-0.1)$ px for the goat, $(127.6,0.1)$ for the cow, $(143.9,-0.1)$ for the pigs, $(96.1,0.0)$ for the bicycle, $(0.3,-112.9)$ for the paraglider, and $(80.0,-95.8)$ for the cart. Every executed offset lies within 1 px of its command, showing that the calibrated controller scales to commands up to three times larger than the matched requests. Pixel checks confirm that background composition leaves the decoded foreground core unchanged, so the relocation is produced by the measured hidden writes.

\begin{figure*}[t]
\centering\includegraphics[width=\textwidth]{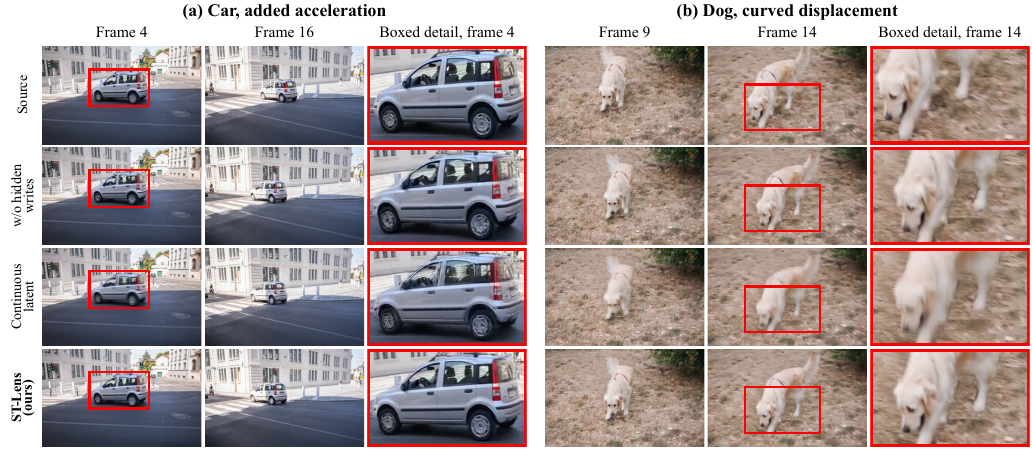}
\caption{\textbf{Measured hidden writes determine subject fidelity.} Rows share masks, background, noise, sampler, and command; red rectangles use identical coordinates and are enlarged at right. Without hidden writes the dog's face and harness blur, and continuous latent transport doubles the car's wheel contours. ST-Lens keeps single sharp contours.}
\label{fig:hiddenwrite}
\end{figure*}

\subsection{Component ablations}
\label{sec:ablation}
\begin{table*}[t]
\begin{minipage}[t]{.49\textwidth}

\centering\small\renewcommand{\arraystretch}{1.6}\setlength{\tabcolsep}{3pt}
\caption{\textbf{Write-support ablation.} Reversal requests with the same six directions, two fitting rounds, and 10\% cap; only the write support changes. Joint AP uses the original query policy. Bold marks best joint AP and vector error.}
\label{tab:support}
\begin{tabular}{@{}lrrr@{}}\toprule
Support & Joint AP\up & Vec. EPE\down & FG SSIM\up\\\midrule
Temporal regions & 72.67 & 0.29 & 0.7684\\
Supplied-mask regions & 79.33 & 0.29 & 0.7686\\\midrule
ST-Lens descriptor regions & \textbf{99.67} & \textbf{0.27} & 0.7678\\
\bottomrule\end{tabular}

\end{minipage}\hfill
\begin{minipage}[t]{.49\textwidth}

\centering\small\renewcommand{\arraystretch}{1.6}\setlength{\tabcolsep}{3pt}
\caption{\textbf{Hidden-write ablation.} Twelve DAVIS clips with continuous spatial commands, shared masks, restored backgrounds, noise, and sampling. Trusted position AP uses all 21 frames. Velocity error is in pixels. Bold marks the best value.}
\label{tab:hiddenwrite}
\begin{tabular}{@{}lrrrr@{}}\toprule
Variant & Pos. AP\up & FG SSIM\up & Grad. cos.\up & Vel. err.\down\\\midrule
w/o hidden writes & 88.95 & 0.7640 & 0.7163 & 1.546\\
Continuous latent & 82.71 & 0.6456 & 0.4801 & 2.976\\
\midrule
ST-Lens (ours) & \textbf{91.86} & \textbf{0.8968} & \textbf{0.8811} & \textbf{1.009}\\
\bottomrule\end{tabular}

\end{minipage}
\end{table*}

\paragraph{Feature-derived write supports.}
The region-selection ablation holds six directions, two fitting rounds, and the 10\% cap fixed, changing only where each proposal can act. Descriptor supports derived from ST-Lens readout raise joint AP from 72.67\% for temporal regions and 79.33\% for supplied-mask regions to 99.67\% (Table~\ref{tab:support}), and give the lowest vector error. The support determines which hidden tokens a proposal can modify and therefore which writes the response fit can combine. Localization and calibration are thus complementary: correct supports give the fit the right candidates, and the measured response gives each candidate the right strength.

\paragraph{Assigning each response to its write.}
RCRE relies on every measured column belonging to the write that produced it. We test this by shuffling the pairing of responses and proposals while retaining the reference, noise, write site, and cap. On a matched vehicle edit across two seeds, mean registration error rises from 0.327 px for ST-Lens to 5.309 px with shuffled responses, a 16-fold increase, and the shuffled fit produces a displaced duplicate of the vehicle. Full paired controls appear in the supplementary material.

\paragraph{Measured hidden writes.}
Twelve DAVIS clips receive continuous spatial commands with every auxiliary operation fixed. Disabling the hidden writes lowers foreground SSIM from 0.8968 to 0.7640 and gradient cosine from 0.8811 to 0.7163, and raises velocity error from 1.009 to 1.546 px (Table~\ref{tab:hiddenwrite}). The paired 95\% intervals for ST-Lens minus the bypass are $[1.54,4.42]$ points for AP and $[0.1108,0.1561]$ for SSIM, both excluding zero. Continuous latent transport with the same fit lowers AP by 9.15 points. Figure~\ref{fig:hiddenwrite} shows that the measured writes keep the car's contours and the dog's face sharp, adding 0.133 foreground SSIM under identical auxiliary processing.

\newpage
\section{Conclusion}
Localizing a subject inside a diffusion transformer does not tell an editor how a hidden write will change the video. ST-Lens measures the signed, coordinate-resolved effect of each candidate write at the current state, and RCRE turns these measurements into budgeted, verified interventions. Held-out prediction, rollout motion control, matched editing, and ablations consistently favor this design, establishing measured response as the link between internal correspondence and calibrated editing. Needing only forward passes of the frozen suffix, the measurement applies to any spatiotemporal diffusion transformer.
\label{main:end}

\FloatBarrier
\raggedbottom
\nobalance
\section*{LLM Usage Statement}
\label{sec:llmuse}
OpenAI Codex assisted with experimental implementation, execution and evidence checking, manuscript revision, and figure assembly. Numerical results were computed from recorded experiment outputs. Experimental panels show saved model generations with layout, cropping, and annotation. The teaser and overview are conceptual diagrams. The authors are responsible for verifying the scientific claims, references, and final submission.

{\small\bibliographystyle{ieeenat_fullname}\bibliography{references,auxiliary_references}}
\label{references:end}

\FloatBarrier
\raggedbottom
\appendix
\section*{Appendix}
\noindent This supplement tests response-guided control on standard full-precision MiniMax H3, develops the Wan evidence supporting the main paper, and evaluates Hunyuan across datasets. The selected experiments test correspondence accuracy, measured-response calibration, and matched editing quality. Each complete cohort retains all compared methods and metrics under its stated backbone-specific protocol; qualitative examples illustrate these cohort-level results.
\section{MiniMax H3: standard full-precision experiments}
\label{app:minimax}
ST-Lens transfers to the standard full-precision MiniMax H3 model (FL2VA) without LoRA. On the complete eight-case DAVIS editing cohort, its terminal variant reaches 50.84\% Joint AP versus 14.85\% for DiTFlow and 10.45\% for HALO. Vector EPE decreases by 71.4\% relative to DiTFlow. This extends the tested backbone coverage beyond Wan and Hunyuan.

\paragraph{Matched protocol.}
All seven editing methods use seed 20261121, six Euler steps, initial noise level 0.5, CFG 1, and the same masks and source-only Telea-repaired references. Four cases request delayed rightward translation and four request temporal reversal. H3 represents 21 source frames with seven native temporal bins on a $12\times20$ spatial grid; its 22 decoded frames are uniformly resampled to 21. Independent RAFT Large evaluates the clips. Tables report macro averages over all eight cases. This cohort uses a single seed and H3-specific method ports.

\begin{table*}[t]
\centering
\centering
\caption{MiniMax H3 reference-conditioned editing on eight DAVIS cases: raw decoded output. Seven methods share the inputs and evaluation. Joint AP and residue are percentages. External baselines precede implementation controls and ST-Lens.}
\label{tab:minimax-raw-editing}
\small\setlength{\tabcolsep}{5pt}\renewcommand{\arraystretch}{1.08}
\begin{tabular}{lrrrrrr}\toprule
Method & Joint AP \up & Vec. EPE \down & Angle \down & FG SSIM \up & BG MAE \down & Residue \down\\\midrule
DiTFlow (H3 port) & 14.85 & 26.64 & 37.33 & 0.2519 & 0.0587 & 3.88\\
HALO + DIFT (H3 port) & 10.45 & 24.81 & 35.26 & 0.2486 & 0.0594 & 2.58\\
\midrule
No write & 12.76 & 24.71 & 38.26 & 0.2516 & 0.0586 & 3.93\\
Reference initialization & 21.19 & 10.16 & 18.49 & 0.3588 & 0.0591 & \textbf{1.13}\\
Direct inverse control & 50.70 & 8.03 & 14.46 & \textbf{0.4574} & \textbf{0.0571} & 1.51\\
Diagonal ablation & \textbf{50.84} & \textbf{7.63} & \textbf{14.43} & 0.4571 & 0.0571 & 1.51\\
\midrule
ST-Lens (H3 terminal variant) & \textbf{50.84} & \textbf{7.63} & \textbf{14.43} & 0.4571 & 0.0571 & 1.51\\
\bottomrule\end{tabular}

\end{table*}

\paragraph{Response-guided control at the output interface.}
The H3 variant writes at the final block, where the inverse output-head direction and hidden state share coordinates. Content/RoPE affinities define foreground/background supports across three temporal windows, with a write cap of 0.1. Raw FG SSIM increases from 0.2519 (DiTFlow) to 0.4571 (ST-Lens). Diagonal and joint fitting yield identical hashes on all eight cases: disjoint supports and tokenwise terminal responses do not test an off-diagonal coupling advantage. Direct inverse reaches 50.70\% raw Joint AP, accounting for much of the editing gain here.

\paragraph{Rendering and baseline adaptations.}
The raw-output evaluation retains generated background error. DiTFlow uses attention motion fields, latent optimization, and reference K/V injection. HALO uses DIFT correspondence and two guided steps out of six. Its entropy threshold selects all 56 heads at each of 21 pilot injection layers; selective-head separation is unverified in this local H3 port.

\subsection{Readout on natural videos}
The DAVIS readout comparison includes all 30 videos and twelve methods. Up to six point queries per video are decoded at six evaluation times, excluding the first query frame from accuracy. Temporal interpolation is uniform. The evaluator uses the same point and motion definitions across methods; no occlusion head is scored. This section presents DAVIS, where the response-guided descriptor improves localization and motion-direction recovery.

\begin{table*}[t]
\centering
\centering
\caption{MiniMax H3 readout on TAP-Vid-DAVIS (30 videos). AP is in percent; EPE uses normalized 256-coordinate units, angle is in degrees, and speed is relative error. External methods are component ports; controls follow the divider.}
\label{tab:minimax-davis-readout}
\small\setlength{\tabcolsep}{5pt}\renewcommand{\arraystretch}{.98}
\begin{tabular}{lrrrrrr}\toprule
Method & Pos. AP \up & Joint AP \up & Mov. Joint \up & Vec. EPE \down & Angle \down & Speed \down\\\midrule
DiffTrack / common decoder & 14.89 & 10.96 & 10.94 & 46.96 & 57.39 & 0.3870\\
DiTFlow QK/AMF & 20.72 & 15.88 & 15.31 & 24.55 & 48.85 & 0.3255\\
HALO motion heads & 24.04 & 18.36 & 17.52 & \textbf{19.24} & 44.13 & 0.2988\\
DIFT / common decoder & 17.82 & 12.65 & 11.52 & 30.15 & 53.28 & 0.3243\\
HALO SCR + DIFT & 17.47 & 12.57 & 11.32 & 25.39 & 55.39 & 0.3480\\
\midrule
Static prediction & 10.24 & 8.56 & 5.92 & 24.29 & 180.00 & 1.0000\\
Hidden features & 13.64 & 9.73 & 8.76 & 43.90 & 61.44 & 0.3856\\
Content features & 12.57 & 8.37 & 8.67 & 53.68 & 59.54 & 0.3929\\
RoPE features & 10.48 & 8.42 & 8.70 & 56.95 & 63.70 & 0.4179\\
Descriptor only & 11.83 & 8.43 & 8.77 & 53.56 & 60.69 & 0.3902\\
Response only & 21.61 & 15.99 & 14.73 & 27.52 & 47.82 & 0.3156\\
\midrule
ST-Lens (H3 readout) & \textbf{26.91} & \textbf{20.51} & \textbf{19.49} & 20.84 & \textbf{38.70} & \textbf{0.2751}\\
\bottomrule\end{tabular}

\end{table*}

On DAVIS, ST-Lens achieves the best position, joint, and moving-joint AP, and the lowest angle and speed errors among the listed methods. HALO motion heads have lower vector EPE. Combining the descriptor with the measured response raises Joint AP from 15.99\% (response only) to 20.51\%, supporting the use of correspondence and response together for this readout task.

\paragraph{Execution and evidence.}
An RTX PRO 6000 Blackwell Server Edition GPU ran H3 with BF16 weight storage, FP32 arithmetic, and a quantized text encoder. Editing means were recomputed from 56 per-case records per rendering stage. Readout values follow the supplied aggregate, with coverage checked per metric. Protocols and output hashes accompany the results.

\subsection{Qualitative transfer}
\label{app:minimax-visuals}
The six cases below retain the server comparison's common frame indices and red-box crops. All three panels show raw decoded output. The top row is the shared edit reference. Baseline and control rows precede ST-Lens. Numerical aggregates include all eight cases.
\begin{figure*}[tp]
\centering
\includegraphics[page=1,width=\textwidth,height=.78\textheight,keepaspectratio]{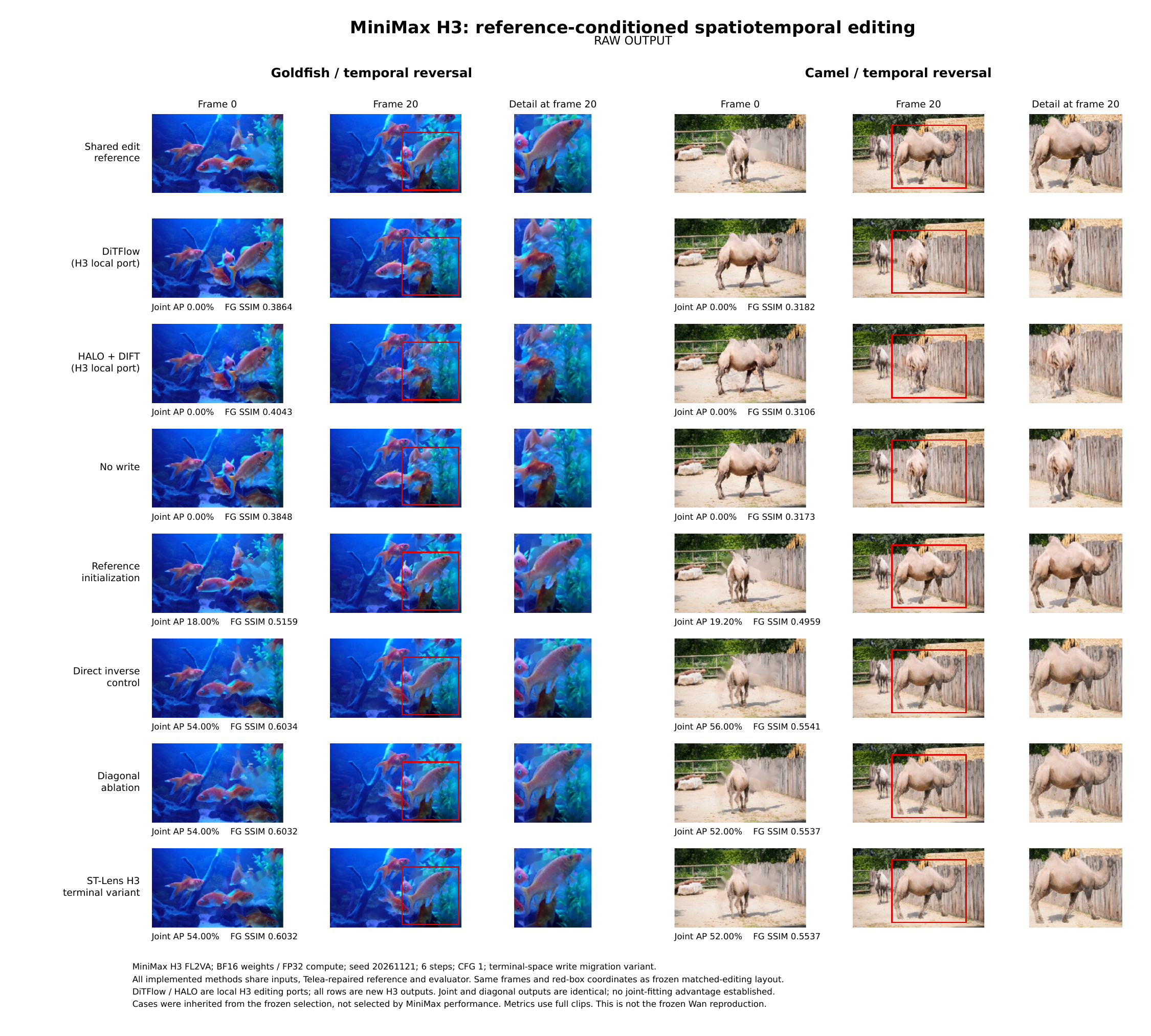}
\caption{\textbf{MiniMax H3. Goldfish and camel: temporal reversal.} Raw output. The endpoint appearances are closer to the edit reference in the terminal-control rows; the full frames retain visible rendering artifacts. Red boxes and magnification are shared across rows.}
\label{fig:minimax-1}
\end{figure*}

\begin{figure*}[tp]
\centering
\includegraphics[page=2,width=\textwidth,height=.78\textheight,keepaspectratio]{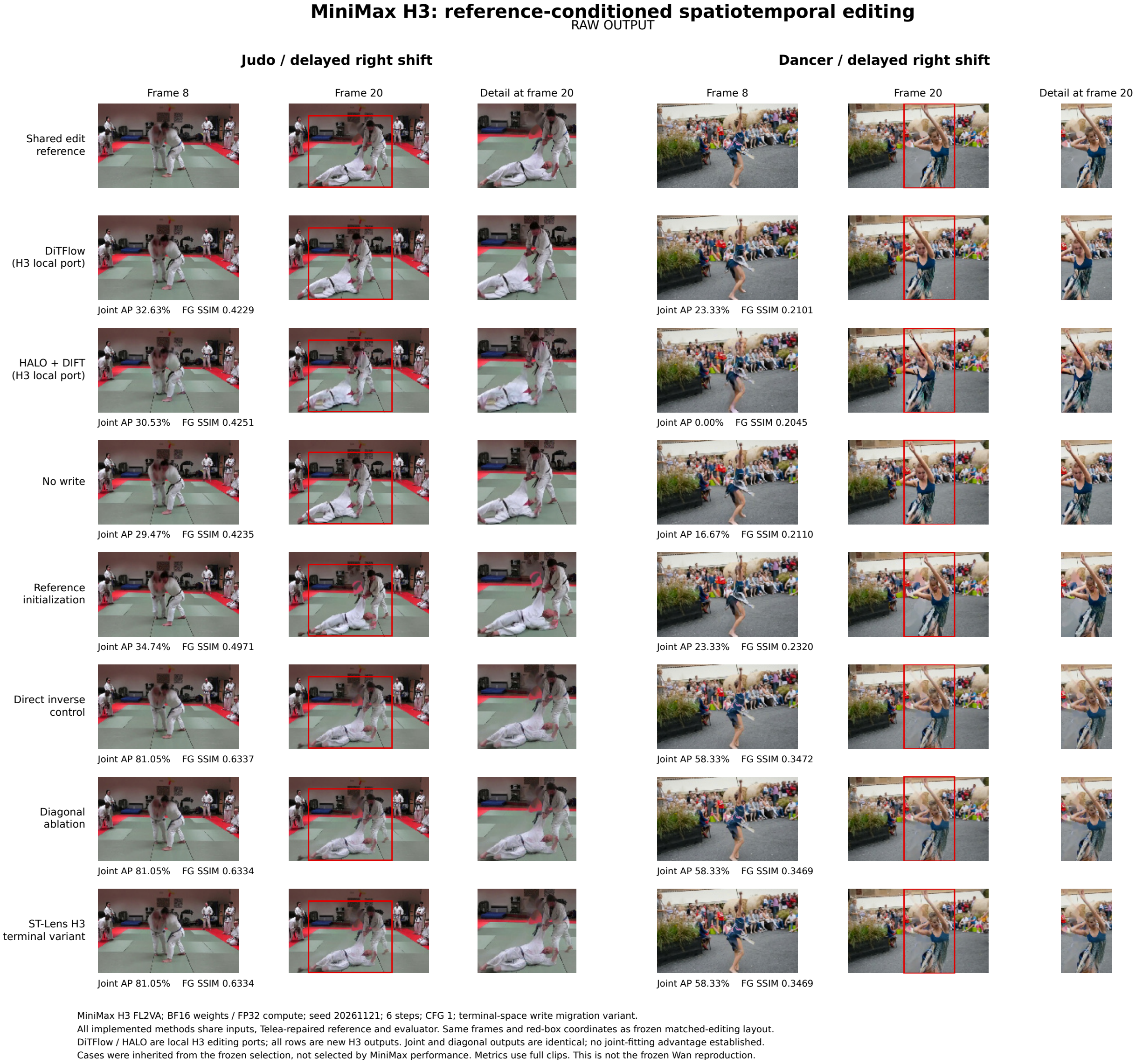}
\caption{\textbf{MiniMax H3. Judo and dancer: delayed rightward translation.} Raw output. The final-frame crops expose subject placement relative to the shared reference. Direct inverse, diagonal, and ST-Lens variants make similar changes in these cases. Red boxes and magnification are shared across rows.}
\label{fig:minimax-2}
\end{figure*}

\begin{figure*}[tp]
\centering
\includegraphics[page=3,width=\textwidth,height=.78\textheight,keepaspectratio]{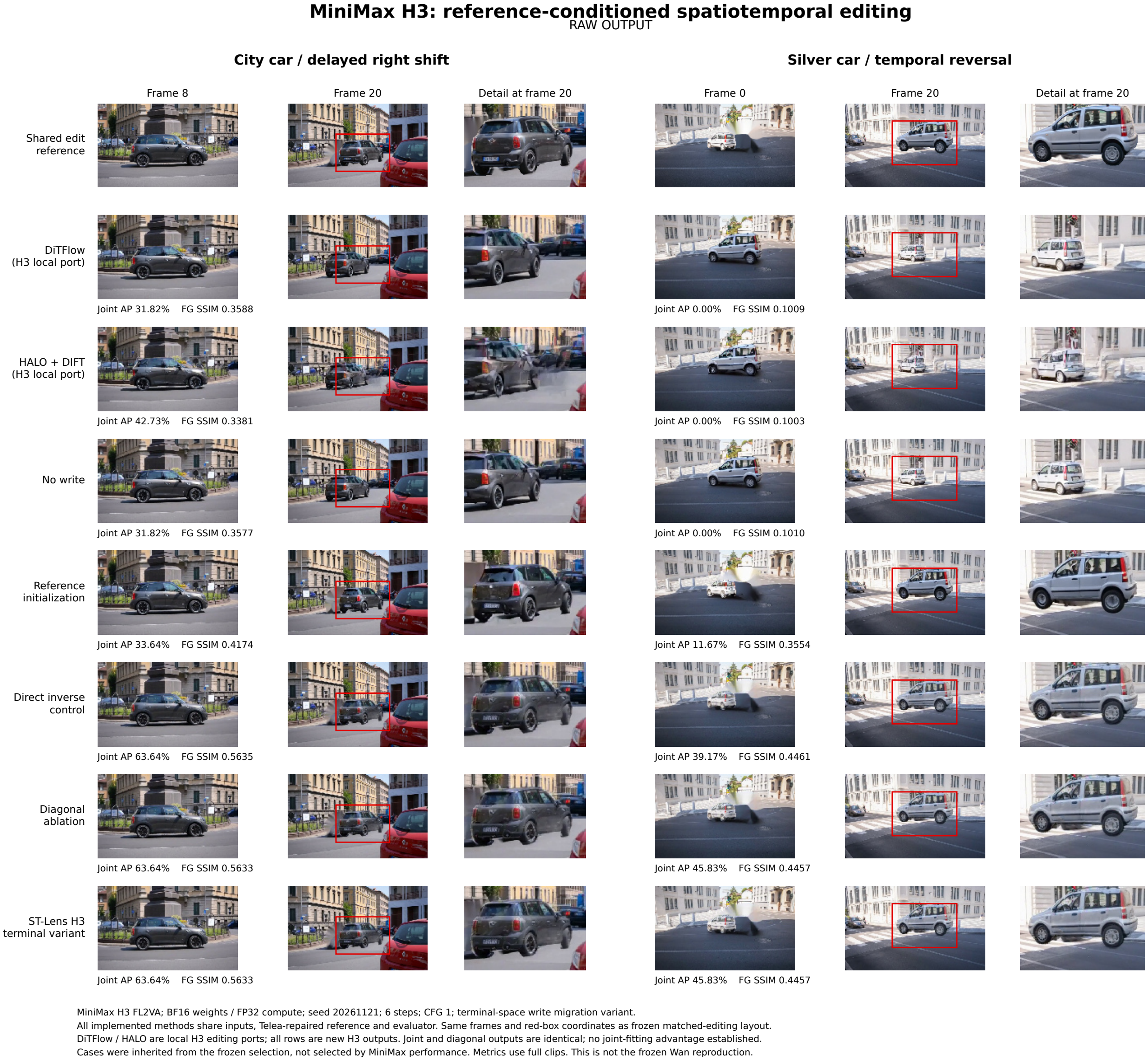}
\caption{\textbf{MiniMax H3. City car and silver car: translation and reversal.} Raw output. Matched windows show vehicle placement and shape at the same times for every method. Red boxes and magnification are shared across rows.}
\label{fig:minimax-3}
\end{figure*}

\clearpage
\section{Wan: supplementary results}
\label{app:wan}
These experiments support the submitted paper's distinction between spatiotemporal correspondence and measured intervention response. Alignment controls test readout, withheld motion requests test calibration, and matched video edits test the resulting control. The theoretical analysis and controller implementation below use the same notation as the main paper. Archived cohorts retain their own stated seeds and evaluation settings.
\subsection{Reading aligned spatiotemporal responses}
\label{app:readout}
The response map contributes object-specific spatial and temporal information to ST-Lens. A second video domain tests correspondence transfer; controlled map permutations test which alignments carry the gain.

\paragraph{Protocol.}
The frozen Wan configuration evaluates all 30 TAP-Vid-DAVIS and 50 TAP-Vid-RGB-Stacking videos at seed 20261117. Each video supplies 21 uniformly sampled frames at $640\times384$, six evaluated times, and up to six deterministic first-frame queries, giving 468 queries. One-based block 26 at noise 0.6 supplies content and rotary-position QK descriptors; block 16 at noise 0.3 supplies finite-response energy. Response weight is 0.5. Values are macro-averaged over source videos in normalized $256\times256$ coordinates. Paired confidence intervals use 2,000 video bootstrap samples. Baselines are local correspondence-component adaptations with the feature contexts and decoders named in the table.

\paragraph{Correspondence transfer.}
ST-Lens reaches 57.05\% Position AP and 51.16\% Joint AP on RGB-Stacking. Relative to descriptor-context DiffTrack, these gains are 12.08 percentage points (95\% CI 9.76--14.42) and 14.07 points (11.62--16.67). Vector error also decreases from 12.25 to 11.30. Table~\ref{tab:wan_readout} reports all six readout measures for all eight deployed configurations. This table extends the main paper's readout comparison to object manipulation.

\subsubsection{Spatial, temporal, and query alignment}
We preserve the descriptors and supplied initial query while disrupting future response maps. Temporal shuffling reorders response frames; spatial shuffling permutes response locations. Three fixed repetitions are averaged within video. Joint AP rises from 21.43\% to 26.24\% on DAVIS and from 25.24\% to 51.16\% on RGB-Stacking when the aligned response is added. Temporal shuffling gives 18.19\% and 46.76\%; spatial shuffling gives 2.32\% and 5.14\%. The paired confidence intervals favor the aligned response over both controls on both datasets.

Query exchange substitutes another query's future response map while preserving the supplied first-frame observation. The matched subset contains 29 DAVIS videos and all 50 RGB-Stacking videos. Joint AP is 27.14\% versus 5.17\% on DAVIS and 51.16\% versus 4.72\% on RGB-Stacking. Thus the useful response is associated with the queried object as well as its location and video time.
\begin{table*}[t]
\centering\small\setlength{\tabcolsep}{7pt}
\caption{\textbf{The response must match video time, location, and query.} Frozen Wan features, three randomized repetitions per shuffling control. AP values are percentages. The query-exchange test has its own matched subset, so its full-method row is reported separately.}
\label{tab:alignment}
\begin{tabular}{@{}llrrrr@{}}\toprule
Dataset & Variant & Videos & Position AP\up & Joint AP\up & Vector EPE\down\\\midrule
DAVIS & Descriptor only & 30 &28.93&21.43&21.70\\
& Time-shuffled response &30&25.06&18.19&28.79\\
& Space-shuffled response &30&4.83&2.32&70.93\\
& ST-Lens (ours) &30&\textbf{34.74}&\textbf{26.24}&\textbf{14.78}\\\cmidrule(lr){2-6}
& Wrong-query response &29&8.25&5.17&33.16\\
& ST-Lens, matched subset &29&\textbf{35.93}&\textbf{27.14}&\textbf{13.34}\\\midrule
RGB-Stacking & Descriptor only &50&33.51&25.24&22.80\\
& Time-shuffled response &50&54.87&46.76&15.25\\
& Space-shuffled response &50&7.25&5.14&47.30\\
& ST-Lens (ours) &50&\textbf{57.05}&\textbf{51.16}&\textbf{11.30}\\\cmidrule(lr){2-6}
& Wrong-query response &50&7.87&4.72&42.54\\
& ST-Lens, matched subset &50&\textbf{57.05}&\textbf{51.16}&\textbf{11.30}\\
\bottomrule\end{tabular}
\end{table*}

\paragraph{Map scaling and first-frame anchoring.}
Removing normalization gives Joint AP 25.45\% on DAVIS and 46.17\% on RGB-Stacking; removing first-frame calibration gives 23.87\% and 38.07\%. The full method reaches 26.24\% and 51.16\%. These paired controls support comparable map scales and anchoring to the known initial query.

\paragraph{Numerical consistency.}
Central-difference estimates at relative write amplitudes 0.01 and 0.02 differ by a median 0.256\% on DAVIS and 0.157\% on RGB-Stacking. Their 95th percentiles are 0.339\% and 0.348\%, over 168 and 300 queries. The cached-feature ablations reproduce the stored full-method trajectories within $10^{-6}$ pixels. Randomized repetitions are averaged within video before statistical analysis.

\subsection{Correspondence transfer to object manipulation}
\label{app:matrix}
The eight configurations use the same frozen Wan features and the RGB-Stacking cohort specified in Section~\ref{app:readout}. Relative to descriptor-context DiffTrack, ST-Lens improves Joint AP from 37.09\% to 51.16\%. Every method and metric in this comparison is retained; bold marks the measured optimum.
\begin{table*}[t]
\centering

\centering\footnotesize\renewcommand{\arraystretch}{.92}\captionsetup{skip=3pt}
\caption{Wan / RGB-Stacking: feature readout.}
\label{tab:wan_readout}
\setlength{\tabcolsep}{5pt}
\begin{tabular*}{\textwidth}{@{\extracolsep{\fill}}lrrrrrr@{}}
\toprule
Method & Position AP\up & Joint AP\up & Moving Joint\up & Vector EPE\down & Angle\down & Speed error\down\\\midrule
DiTFlow QK/AMF & 24.56 & 14.92 & 14.18 & 36.72 & 63.45 & 0.391\\
HALO + DIFT & 43.76 & 35.05 & \textbf{24.30} & 15.75 & 52.46 & 0.341\\
DiffTrack / common decoder & 25.20 & 15.71 & 16.15 & 37.44 & 52.48 & 0.322\\
DiffTrack / tuned decoder & 26.16 & 18.31 & 16.51 & 28.16 & 47.62 & 0.319\\
QK/AMF / common decoder & 23.32 & 14.15 & 15.23 & 36.27 & 51.73 & 0.331\\
QK/AMF / descriptor context & 37.71 & 29.88 & 18.28 & 13.55 & 47.43 & 0.290\\
DiffTrack / descriptor context & 44.98 & 37.09 & 21.40 & 12.25 & \textbf{43.02} & \textbf{0.286}\\
\midrule
ST-Lens (ours) & \textbf{57.05} & \textbf{51.16} & 21.01 & \textbf{11.30} & 48.75 & 0.326\\
\bottomrule\end{tabular*}
\par\smallskip\raggedright\footnotesize Completed: 50 source videos, 21 input frames, six evaluated times, up to six first-frame queries. AP is in percent; distances and direction use normalized isotropic coordinates.

\par\vspace{5pt}

\end{table*}

The response-shuffling controls in Section~\ref{app:readout} test whether the gain depends on alignment with video time, spatial position, and query identity. The separate DAVIS alignment cohort uses the archived seed-20261117 protocol and is not substituted for the submitted paper's primary readout aggregate.

\subsection{Calibrating the effect of a hidden write}
\label{app:motionprotocol}
\begin{figure*}[t]
\centering\includegraphics[width=.46\textwidth]{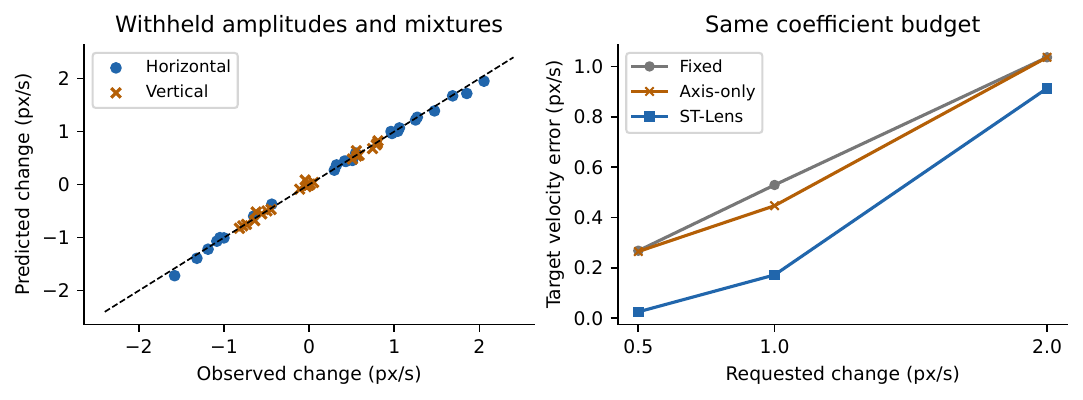}\hfill\includegraphics[width=.46\textwidth]{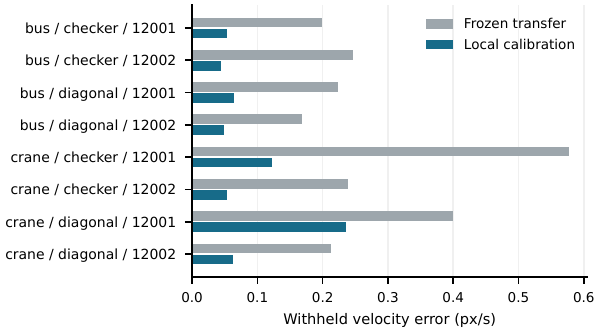}
\caption{Controlled response tests. Left, withheld velocity predictions and requested-amplitude control. Right, response prediction in all eight new geometry/background/seed contexts. The experiments use the protocol described above.}
\end{figure*}
The original cohort uses toy car and toy robot with seeds 31415 and 27182. Sources move rightward at 32 px/s. Donors move downward at 32 px/s or rightward at 64 px/s. Clips have 17 frames at 16 fps and $384\times256$. Each source and donor starts from $0.4z+0.6\epsilon$ with matched noise. Eight Euler steps use $\sigma_i=0.6(1-i/8)$ and CFG 1.

At blocks 27 and 29, donor-minus-source attention outputs before the output projection form the two write directions. Each direction is normalized to 0.1 times its source-site RMS at that step. The stored schedule is replayed on the evolving edited latent. Four rollouts at $(\pm0.25,0)$ and $(0,\pm0.25)$ estimate the central-difference matrix. Withheld coefficients are $(\pm0.5,0)$, $(0,\pm0.5)$, $(0.35,0.35)$, and $(-0.35,0.35)$. A fixed chroma-component tracker estimates velocity from a least-squares fit across frames.

Fixed uses the request magnitude divided by four on its intended column. Axis-only keeps the expected vertical component of the direction column and horizontal component of the speed column. Full uses both signed components. Ridge strength is $10^{-4}\max(\|B\|_2^2,10^{-8})$ and the shared coefficient cap is 0.5. No target video enters the coefficient fit. Donor videos construct the directions.

The initial phase has 76 complete outputs and 608 model forwards. The amplitude follow-up repeats references and calibration, giving another 76 outputs. These 152 outputs share four context units. The new-geometry study uses bus and crane, checker and diagonal backgrounds, and seeds 12001/12002. It retains all eight contexts and 168 outputs. Frozen transfer averages the original four calibration matrices before these new outputs are generated. Local calibration uses four additional rollouts per context.

The motion objective fits two velocity components. Its background outcomes accompany target error in Table~\ref{tab:transfer}. Background masks are the dilated union of source and donor masks, used for evaluation. The coefficient cap is fixed across controllers, so target error measures how effectively each fit uses the same available write budget.

\subsubsection{Transfer to new objects and backgrounds}

\begin{table}[t]
\centering\small\setlength{\tabcolsep}{3.5pt}
\caption{\textbf{Motion control on new combinations.} Two geometries, two backgrounds, two seeds, and 16 requests of 0.5 px/s. BG MAE is $\times10^3$. Local fits use four calibration rollouts per context. Bold marks the lowest target error. BG reports the accompanying preservation cost.}
\label{tab:transfer}
\begin{tabular}{@{}lrr@{}}\toprule
Controller & Error (px/s)\down & BG\down\\\midrule
Fixed coefficient & .260 & .129\\
Axis-only response & .275 & .217\\
Frozen response transfer & .167 & .233\\
\midrule
ST-Lens local (ours) & \textbf{.048} & .229\\
\bottomrule\end{tabular}
\end{table}

\begin{table}[t]
\centering\small\setlength{\tabcolsep}{2pt}
\caption{\textbf{Regional control.} Error is percent, and leakage is outside response relative to Full8. Bold error and leakage compare restricted observers. Full8 is a higher-budget reference.}
\label{tab:regional}
\begin{tabular}{@{}lrrrr@{}}\toprule
Observer & Pass\up & Error\down & Leak\down & Calls\down\\\midrule
Pullback, adaptive & \textbf{41/48} & 3.600 & 1.130 & 8.625\\
QKV, adaptive & \textbf{41/48} & 3.686 & 1.163 & 9.000\\
Random, completion & 36/48 & 13.705 & 1.168 & \textbf{8.500}\\
Full8 reference & \textbf{41/48} & 2.679 & 1.000 & 11.875\\\midrule
ST-Lens, adaptive & \textbf{41/48} & \textbf{3.363} & \textbf{1.102} & 8.750\\
\bottomrule\end{tabular}
\end{table}

The fixed-gain, axis-only, and full-response fits share candidate directions and the coefficient cap. Full-response fitting uses both components of each measured velocity response. New-object tests retain the layers, observer, and calibration settings. Local calibration improves prediction in all eight bus/crane, background, and seed combinations. Mean prediction error is 0.08530 px/s against 0.28306 for frozen transfer. Over 16 requests of magnitude 0.5 px/s, target errors are 0.04822 for local calibration, 0.16693 for transfer, and 0.25993 for fixed coefficients. These contexts give 168 complete outputs. Regional native-output controls use a separate budgeted dictionary, with the larger-budget Full8 reference labeled in the table.

\subsection{Response-guided video editing}
\label{app:editing}
\subsubsection{Shared inputs and evaluation}
The archived Wan reference-editing cohort has twelve DAVIS videos~\cite{davis}: car-shadow, dog, horsejump-high, camel, dance-twirl, dogs-jump, drift-straight, gold-fish, judo, kite-surf, scooter-black, and car-roundabout. Each receives delayed translation and foreground reversal. All methods share 21 frames at $640\times384$, 12 UniPC steps, CFG 3, source noise 0.5, seed 42, target references, and official masks. ST-Lens uses six directions at block 28, two fitting rounds, and a 10\% hidden-RMS cap on frozen Wan2.1-T2V-1.3B~\cite{wan}.

\paragraph{External interfaces.}
DiTFlow~\cite{ditflow} uses reference attention motion flow at block 16, five Adam updates during each of the first six steps, and reference key/value injection at block 1. HALO~\cite{halo} uses fixed reference motion heads, DIFT semantic correspondence weighted by 0.1, and low-entropy reference-value injection at blocks 16--27. These are local adaptations on the shared backbone. The seven-scene visual extension also includes DiffTrack CAG~\cite{difftrack}, using cross-frame attention perturbation at block 15 with coefficient 0.4 and reference initialization, and FlowDirector V1~\cite{flowdirector}, using its text-editing interface with 25 total and 20 active steps, two noise averages, source CFG 3.5, target CFG 10.5, and shift 12. FlowDirector specifies motion through text rather than an exact pixel-coordinate reference. The panels compare its text-conditioned interface on the same source scenes; coordinate-reference adapters supply the matched numerical comparison.

\paragraph{Geometry and appearance.}
Coordinates are normalized by $\operatorname{diag}(256/640,256/384)$. Position AP is mean thresholded accuracy at 1, 2, 4, 8, and 16 normalized pixels. Joint AP requires both endpoints and their displacement to meet the threshold. Missing detections remain in the denominator. The fixed forward--backward and photometric checks define tracking confidence. Foreground SSIM compares against the supplied reference; background MAE uses RGB in $[0,1]$; residue measures source similarity in vacated pixels. Editing direction angles follow the original RGB-vector convention; the cross-dataset readout tables use isotropic normalized coordinates. These conventions are held fixed within each comparison.

\subsubsection{Natural-scene extension}
The seven matched scenes are goat, cows, pigs, bike-packing, paragliding-launch, motocross-jump, and soapbox. The five primary arms share detailed scene prompts, initial noise 0.5, CFG 3, seed 20261117, 12 UniPC steps, and the same references. ST-Lens uses block-26 content and rotary-position QK support followed by writing before block 28. Six spatial--temporal directions, two rounds, and a 10\% cap define the controller. Exterior-background restoration is shared. Pixel audits confirm that the foreground core equals the raw decoder output.

Table~\ref{tab:wildcases} retains all seven scenes. ST-Lens improves foreground SSIM over the direct inverse proposal on every scene. The mean is 0.7513 versus 0.7257, while Joint AP is 93.36\% versus 91.24\%. The brief-prompt control gives 93.30\% and 0.7517, showing that the recorded effect persists under the two tested prompt formulations. The figures use pigs, bicycle, paraglider, and cart to complement the main paper's goat and cow examples.

\begin{table*}[t]\centering\small
\caption{\textbf{Complete seven-scene extension.} Each entry is Joint AP (percent) / foreground SSIM. Every completed scene is retained. The brief-prompt arm is a separate sensitivity control.}
\label{tab:wildcases}
\resizebox{\textwidth}{!}{\begin{tabular}{@{}lrrrrrr@{}}\toprule
Case & DiTFlow & HALO+DIFT & Ref. init. & Direct & Ours, brief & Ours, detailed\\\midrule
goat & 36.80/0.2099 & 42.40/0.2443 & 44.00/0.2682 & 100.00/0.5728 & 100.00/0.5877 & 100.00/0.5877\\
cows & 2.08/0.2438 & 1.25/0.3200 & 51.25/0.5586 & 97.08/0.8103 & 95.83/0.8424 & 97.08/0.8410\\
pigs & 30.48/0.6354 & 59.05/0.6976 & 53.33/0.7385 & 100.00/0.9107 & 100.00/0.9200 & 100.00/0.9198\\
bike--packing & 0.69/0.1972 & 3.79/0.2697 & 14.83/0.4024 & 76.90/0.7149 & 85.17/0.7597 & 84.14/0.7598\\
paragliding--launch & 4.69/0.2313 & 7.35/0.2720 & 20.20/0.2943 & 75.92/0.6351 & 75.71/0.6572 & 75.92/0.6576\\
motocross--jump & 12.73/0.4030 & 24.85/0.4377 & 10.91/0.4993 & 96.97/0.7601 & 96.36/0.7809 & 96.36/0.7794\\
soapbox & 20.00/0.2280 & 21.54/0.2885 & 27.69/0.4029 & 91.79/0.6763 & 100.00/0.7138 & 100.00/0.7140\\
\bottomrule\end{tabular}}
\end{table*}
\subsubsection{Associating a response with its write}
The vehicle setting in the paired association study tests whether a measured column is assigned to its own candidate write. Complete reference, noise, proposal family, and cap are shared across five coefficient selectors. Two noise seeds use 49 frames at $320\times192$, 25 UniPC steps, shift 8, CFG 6, and a 2.5\% hidden-RMS cap. Four temporal supports partition the 13 latent times; block-28 writes act over sampling steps 3--24.

Joint fitting gives registration RMSE 0.327 pixels, compared with 5.309 for shuffled response-to-write association. Direct and Scalar give 0.327; Gram-diagonal gives 0.348. The shuffled control therefore isolates the value of retaining the correct response identity in this setting. Independent coefficient allocation is evaluated separately from this association effect.

\subsubsection{Preserving the subject during editing}
Twelve paired DAVIS clips each receive a continuous image-plane command and four controller variants, giving 48 generated outputs at seed 20261116. Commands include constant velocity, acceleration, deceleration, and curved displacement. All variants share SAM2 masks~\cite{sam2}, LaMa background reconstruction~\cite{lama}, contact-effect masks, and exterior RGB composition. Generation uses 21 observations, an 81-frame carrier, six UniPC steps, noise 0.25, CFG 3, and a 10\% write cap. The recorded transport decomposition is $d=q+r$, where $q=8\operatorname{round}(d/8)$ and $|r|\le4$ per axis.

Bilinear transport and the complete pipeline share response fitting; their contrast isolates transport. Bypass removes hidden writing while preserving the rendering operations. Direct uses the same inverse proposal, two rounds, cap, and suffix line search. Across all twelve videos, the complete pipeline reaches foreground SSIM 0.8968 and gradient cosine 0.8811, compared with 0.7640 and 0.7163 for Bypass. The paired SSIM gain has 95\% bootstrap interval $[0.1108,0.1561]$.

The complete recipe also improves position AP from 82.71\% for bilinear transport to 91.86\%, with paired improvement interval $[5.82,12.51]$ percentage points. Both arms retain the same response fit. The rider and vehicle panels show the corresponding contour improvement: repeated edges in the bilinear branch give way to coherent rider, wheel, and window structure. The appearance evidence evaluates the recorded rendering recipe and active writing; the response-alignment and motion-calibration tests establish the mechanism.
\subsection{Response prediction and bounded control}
\label{app:theory}

\subsubsection{Regional information retained by the response}
Let $A\in\R^{m\times K}$ be a dictionary-restricted response, $P\in\R^{r\times m}$ a pooling operator, and $q\in\R^m$ a regional query.
\begin{proposition}
The query $q^\top A$ is determined by $PA$ for every $A$ if and only if $q\in\operatorname{range}(P^\top)$.
\end{proposition}
\begin{proof}
If $q=P^\top z$, then $q^\top A=z^\top PA$. If $q$ lies outside this range, its projection $v$ onto $\ker P$ is nonzero and $q^\top v\ne0$. For nonzero $a$, matrices $A_+=va^\top$ and $A_-=-va^\top$ have the same pooled response, zero, but opposite regional query values. Thus the pooled response does not determine the query.
\end{proof}
The statement covers spatial and video-time pooling. A temporal average can suppress an early/late signed contrast, even when the regional responses have substantial energy. Coordinate preservation enables such queries before a controller selects its write.

\subsubsection{Calibration and finite-write error}
For random context-dependent $A_x=J_xD$ with finite second moment and $G=\mathbb E A_x$, any fixed $B$ satisfies
\begin{equation}
\mathbb E\|A_x-B\|_F^2=\mathbb E\|A_x-G\|_F^2+\|G-B\|_F^2.
\end{equation}
The cross term vanishes by the definition of the mean. Hence mean calibration minimizes squared context-independent prediction risk. With estimated calibration $\widehat G$,
\begin{equation}
\Delta F_x(Db)-\widehat G b=(A_x-G)b+(G-\widehat G)b+\mathcal R_x(Db).
\end{equation}
These terms represent context variation, finite-sample calibration error, and finite-write curvature.

Suppose $J_F$ is $L$-Lipschitz along the relevant segments. The integral remainder gives
\begin{equation}
\|F(h+\delta)-F(h)-J_F(h)\delta\|\le\tfrac12L\|\delta\|^2.
\end{equation}
For forward columns $A_k=[F(h+s d_k)-F(h)]/s$,
\begin{equation}
\begin{split}
\|\Delta F_x(Db)-Ab\|\le\;&\tfrac12 L\|Db\|^2\\
&+\tfrac12L|s|\sum_k|b_k|\|d_k\|^2.
\end{split}
\end{equation}
The expression includes both the combined-write remainder and directional finite-difference bias. Actual suffix verification measures the realized finite write. Its acceptance guarantee applies to the fixed state and target used for that test. Later sampling states and final RGB quality are evaluated by complete rollouts.

\subsubsection{Linear coupling and finite nonadditivity}
With $C=A^\top A$, the quadratic fitting objective contains $b^\top Cb$. Scalar fits constrain $b=\beta\mathbf1$ and retain the cross terms in $\mathbf1^\top C\mathbf1$. Gram-diagonal fitting keeps separate coefficients but removes those terms. Joint fitting uses the full matrix and independent coefficients. Scalar versus Joint therefore tests allocation freedom, while Gram-diagonal versus Joint tests response overlap.

For finite writes, define
\begin{equation}
\mathcal C_{ij}(s)=\Delta F(s(d_i+d_j))-\Delta F(sd_i)-\Delta F(sd_j).
\end{equation}
If $F$ is twice continuously differentiable, then $\mathcal C_{ij}(s)=s^2D^2F(h)[d_i,d_j]+o(s^2)$. A linear map has zero defect for every amplitude even when its response columns are nonorthogonal. Numerical precision can dominate a small measured defect, which motivates the FP32 checks accompanying the DAVIS response audit.

\subsubsection{Decoded-motion prediction}
Write $g(b)=m(V_x(b))$ for the completed video-motion observer. If its Jacobian is $L$-Lipschitz within the coefficient ball and $\|\widehat B-J_g(0)\|_2\le\varepsilon$, then
\begin{equation}
\begin{split}
\|g(b)-g(0)-\Delta m^\star\|\le\;&\|\widehat B b-\Delta m^\star\|\\
&+\varepsilon\|b\|+\tfrac12 L\|b\|^2.
\end{split}
\end{equation}
Adding and subtracting $J_g(0)b$ proves the bound. It separates fitting residual, response-estimation error, and curvature. A connected-component observer can change discontinuously when visibility changes. The experiment measures held-out prediction error directly within its recorded tracking regime.

\subsubsection{Reference-controller implementation}
\label{app:implementation}
The terminal head on one token has the form $y=W[(1+s)\odot\operatorname{LN}(h)+m]+b_0$, where $s,m$ depend on the timestep. The proposal uses a double-precision pseudoinverse of $W\operatorname{diag}(1+s)$ augmented by a zero-mean constraint. A null-space component preserves the available normalized activation norm. The original token mean and variance restore hidden coordinates. Feasibility and actual head error are recorded. At an internal block, the resulting terminal-coordinate residual is a candidate direction whose downstream effect is measured.

The 21-frame editor has six latent times. Foreground/background supports crossed with three temporal intervals split the proposal into six directions. The probe step is 0.5. Ridge strength is $10^{-3}$ times the mean diagonal of $A^\top A$. Coefficients lie in $[0,2]$. Disjoint supports give a diagonal write-energy constraint, solved in double precision with SLSQP tolerance $10^{-11}$ and at most 100 iterations. The 10\% RMS cap is relative to the original hidden activation.

Each of two rounds measures six columns and checks full and half fitted writes. Sixteen additional suffix evaluations are therefore required per active step. A suffix evaluation has a different cost from a full model forward. The second round constrains the total accepted displacement and retains the preceding solution. Only the conditional branch is edited. Direct uses the same inverse proposal and verifies its scales without fitting six measured columns.

\subsection{Additional qualitative comparisons}
\label{app:visuals}
\noindent The following panels complement the main paper's goat/cow comparison and car/dog ablation. Baseline rows precede ST-Lens. Columns use common frame indices; red rectangles identify subject details. The Wan comparisons retain the original shared editing requests. Additional text-conditioned interfaces use the schedules specified in Section~\ref{app:editing}.

\begin{figure*}[tp]
\centering
\includegraphics[width=\textwidth,height=.78\textheight,keepaspectratio]{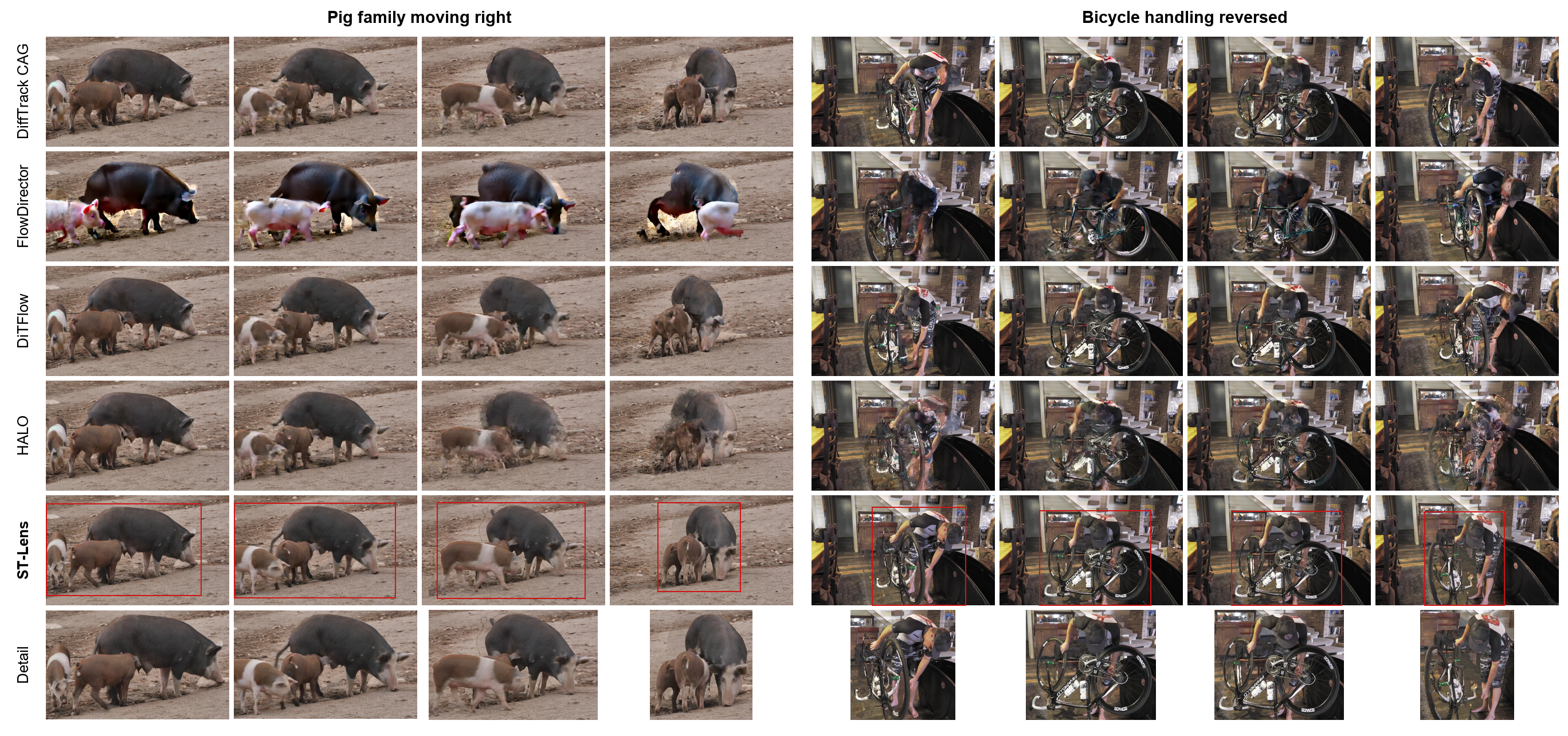}
\caption{\textbf{Wan: pig-group translation and bicycle reversal.} Frames 0, 8, 12, and 20 expose the edited subject's position and temporal order. ST-Lens maintains recognizable group and bicycle structure while following the requested edit. The enlarged details support inspection of appearance; the complete frames retain surrounding scene content.}
\label{fig:wild2}
\end{figure*}
\begin{figure*}[tp]
\centering
\includegraphics[width=\textwidth,height=.78\textheight,keepaspectratio]{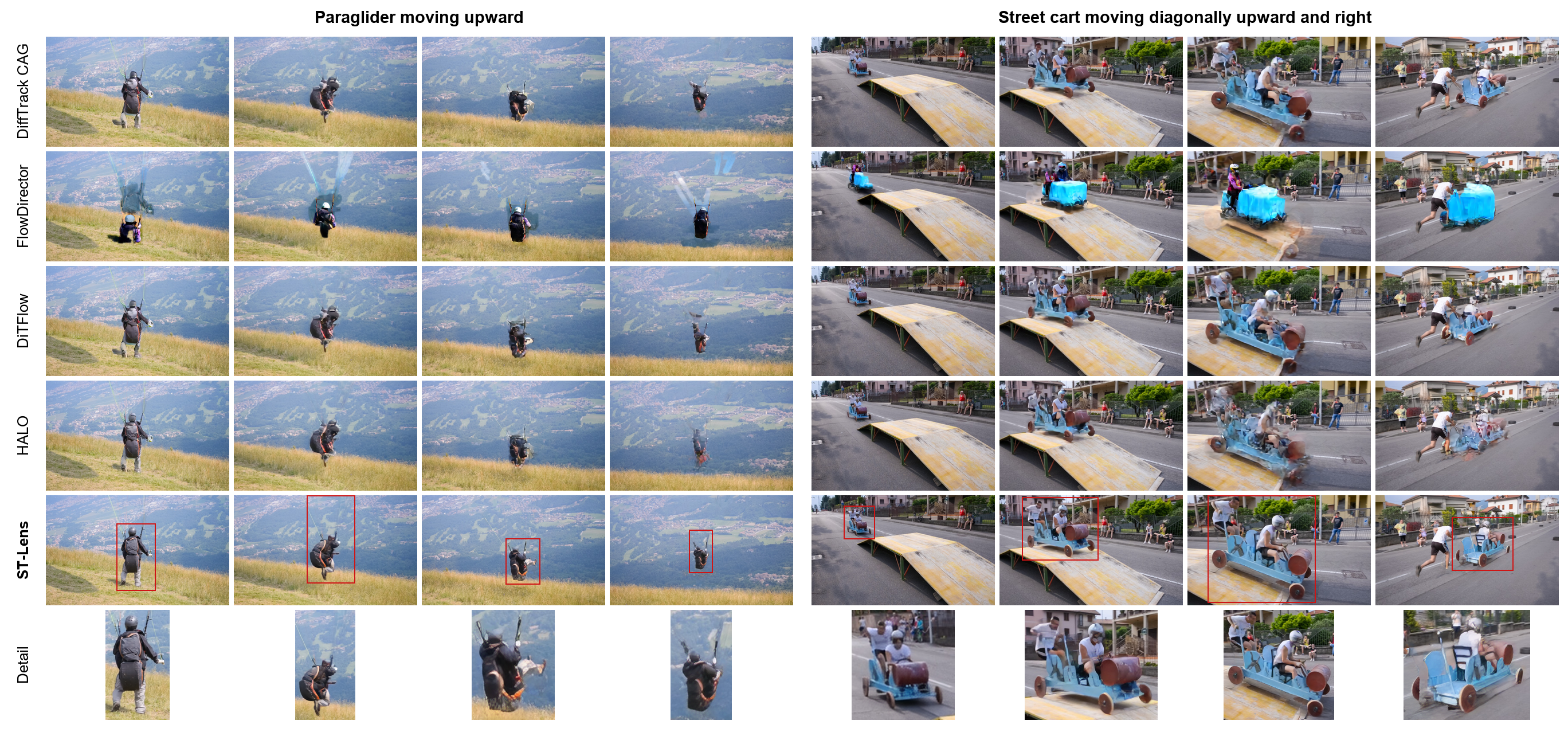}
\caption{\textbf{Wan: paraglider translation and diagonal cart movement.} The additional motion directions test the same response-guided editor without changing its fitting rule. Each row shows the recorded method output. Subject placement and its relationship to ropes, ground, and vehicle structure remain visible in the full frames. All displayed methods retain their original-request conditioning as specified in the protocol.}
\label{fig:wild3}
\end{figure*}

\subsection{Qualitative rendering ablations}
\noindent All variants share the source, masks, background reconstruction, noise, and sampler. Red boxes and crop scales are identical across methods.
\begin{figure*}[tp]
\centering
\includegraphics[width=\textwidth,height=.78\textheight,keepaspectratio]{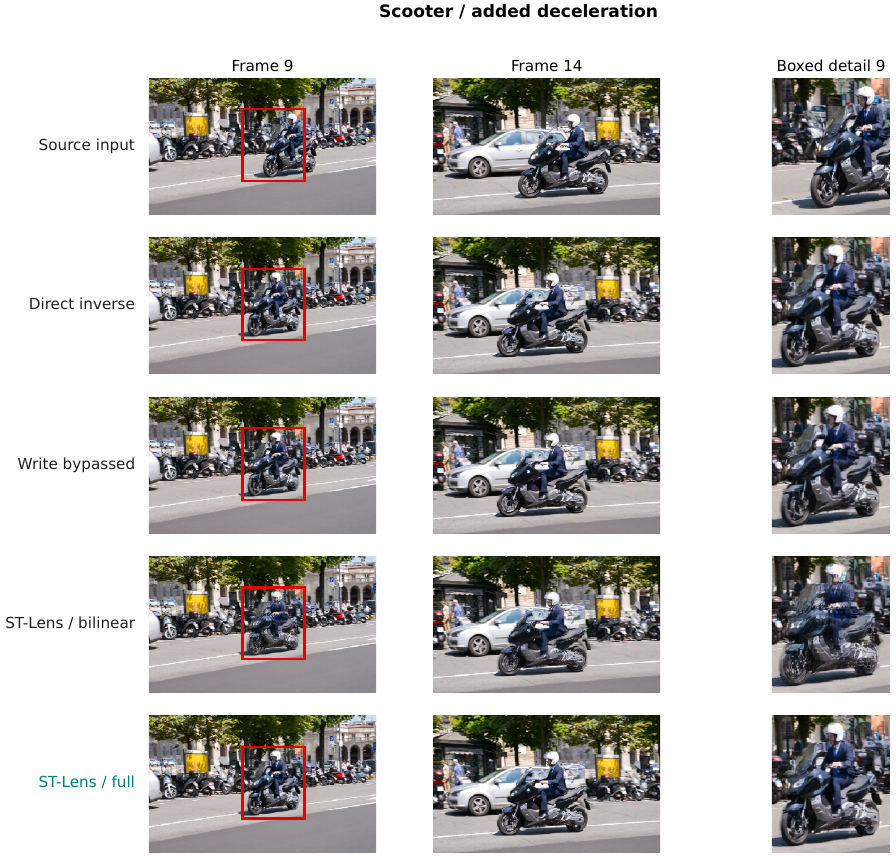}
\caption{\textbf{Rider and scooter under added deceleration.} Matched crops expose repeated rider and wheel edges under bilinear transport. The complete recipe preserves a coherent subject. Bilinear versus full isolates transport; Bypass versus full tests active hidden writing.}
\end{figure*}
\begin{figure*}[tp]
\centering
\includegraphics[width=\textwidth,height=.78\textheight,keepaspectratio]{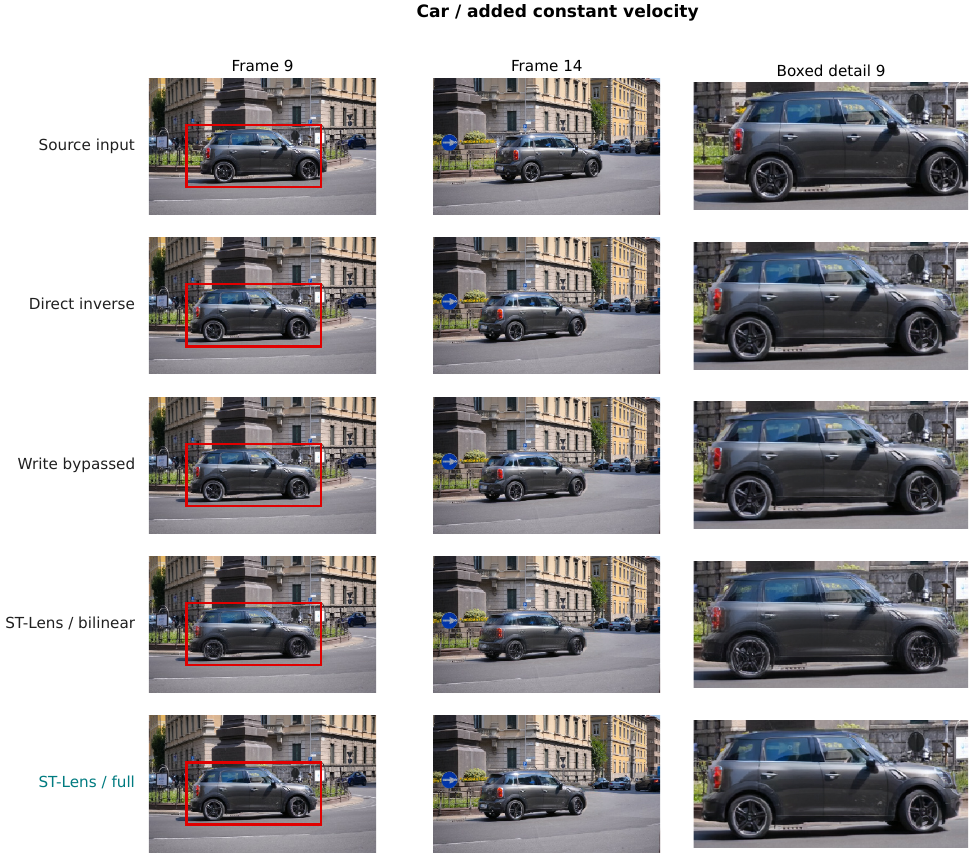}
\caption{\textbf{Vehicle under added constant velocity.} Window and wheel structure remain visible. The complete pipeline preserves the vehicle contour and window structure. Both examples belong to the full twelve-video cohort; its aggregate separates the contributions of hidden writing and transport.}
\end{figure*}

\clearpage
\section{Hunyuan: multi-dataset experiments}
\label{app:hunyuan_group}
Hunyuan tests the response interface on TAP-Vid-DAVIS, TAP-Vid-RGB-Stacking, and six FiVE synthetic scenes. The first two datasets assess feature readout. DAVIS and FiVE provide matched geometric-editing comparisons; natural-scene extensions add translation and temporal reversal requests. Each cohort is evaluated separately under the protocol stated below.
\subsection{Transferring response-guided editing to Hunyuan}
\label{app:hunyuan}
\subsubsection{Shared controller, native backbone}
HunyuanVideo-1.5 supplies its own transformer, conditioning, output head, and VAE. ST-Lens retains signed native-suffix measurements and verification of finite writes. The controller maps Wan block 28 of 30 to Hunyuan block 50 of 54, retaining six supports, two rounds, a 10\% hidden-RMS cap, and one-sided response columns. Editing uses 21 frames at $640\times384$, 12 flow-UniPC steps with shift 1, initial noise 0.5, CFG 3, and seed 42. Source, reference, prompts, and masks are shared across the deployed DiTFlow, HALO, CAG, and ST-Lens adapters.

\subsubsection{Readout accuracy and response alignment}
The FP32 readout protocol maps descriptors to one-based block 47 at noise 0.6 and responses to block 29 at noise 0.3. All 30 DAVIS and 50 RGB-Stacking videos use 21 sampled frames, six evaluation times, and up to six deterministic first-frame queries. Table~\ref{tab:hy_davis} compares all eight readout configurations on DAVIS. ST-Lens leads all six measures, with Joint AP 28.94\%, vector EPE 14.39, and direction error 31.18 degrees.

On RGB-Stacking, ST-Lens gives the lowest vector error (8.99) and direction error (55.52 degrees). DiffTrack with descriptor context gives higher Joint AP (56.97\% versus 54.27\%); correspondence localization and motion readout therefore capture distinct aspects of transfer (Table~\ref{tab:matrix_hunyuan_rgb_stacking_readout}).

The alignment ablation tests the same mechanism across both datasets (Table~\ref{tab:hy_alignment}). Adding the aligned response increases Joint AP over descriptor-only readout by 2.95 percentage points on DAVIS (95\% paired CI 1.50--4.42) and 15.73 points on RGB-Stacking (13.30--17.94). Temporal shuffling gives 21.59\% and 51.46\%, versus 28.94\% and 54.27\% with aligned responses. Spatial and query shuffling produce larger reductions. The preserved gain under a second backbone connects response identity and alignment to accurate correspondence.
\begin{table*}[t]\centering\small\setlength{\tabcolsep}{8pt}
\caption{\textbf{Response alignment transfers to Hunyuan.} All 80 videos enter the descriptor/time/space comparisons. Query exchange uses videos with at least two queries; each full-method row uses exactly its paired subset. AP values are percentages.}
\label{tab:hy_alignment}
\begin{tabular}{@{}lrrrr@{}}\toprule
Variant & Videos & Position AP\up & Joint AP\up & Vector EPE\down\\\midrule
\multicolumn{5}{@{}l}{\textit{DAVIS}}\\
Descriptor only & 30 & 34.10 & 25.99 & 16.77\\
Time-shuffled & 30 & 28.73 & 21.59 & 26.02\\
Space-shuffled & 30 & 7.96 & 3.71 & 61.43\\
ST-Lens (ours) & 30 & \textbf{39.02} & \textbf{28.94} & \textbf{14.39}\\\cmidrule(lr){1-5}
Wrong-query response & 29 & 12.56 & 7.35 & 31.57\\
ST-Lens, matched queries & 29 & \textbf{39.68} & \textbf{29.48} & \textbf{13.96}\\\midrule
\multicolumn{5}{@{}l}{\textit{RGB-Stacking}}\\
Descriptor only & 50 & 47.59 & 38.54 & 12.10\\
Time-shuffled & 50 & 58.78 & 51.46 & 10.72\\
Space-shuffled & 50 & 13.92 & 10.01 & 36.31\\
ST-Lens (ours) & 50 & \textbf{60.20} & \textbf{54.27} & \textbf{8.99}\\\cmidrule(lr){1-5}
Wrong-query response & 50 & 20.71 & 14.40 & 38.65\\
ST-Lens, matched queries & 50 & \textbf{60.20} & \textbf{54.27} & \textbf{8.99}\\\bottomrule\end{tabular}\end{table*}

\subsubsection{Motion and appearance under matched edits}
The eight-scene comparison contains camel, car-roundabout, car-shadow, dance-twirl, gold-fish, horsejump-high, judo, and scooter-black. Each has a fixed reversal or delayed-translation request. ST-Lens improves Joint AP over CAG by 34.27 percentage points, reduces vector error from 6.941 to 2.781, and increases foreground SSIM from 0.5025 to 0.7244. ST-Lens leads all four motion/foreground outcomes in Table~\ref{tab:hunyuanedit} on each of the eight scenes.

Evaluating the same outputs before exterior-background restoration provides a separate raw-output check. ST-Lens reaches Joint AP 81.41\%, vector EPE 1.930, and foreground SSIM 0.7244, versus 46.53\%, 9.890, and 0.5025 for CAG. The motion and subject-preservation gains are therefore present in the decoded generation. Each comparison uses a common output stage for all methods.
\begin{table*}[t]\centering\small\setlength{\tabcolsep}{9pt}
\caption{\textbf{Hunyuan motion control and foreground preservation.} Every method is evaluated on the same cases within each panel. The common exterior-restored stage is used here; raw eight-scene outputs are reported separately. The extension contains goat left-shift, cow reversal, and pig-group right-shift: all three completed four-method cases at the snapshot. Joint AP is a percentage.}
\label{tab:hunyuanedit}
\begin{tabular}{@{}lrrrr@{}}\toprule
Method & Joint AP\up & Vector EPE\down & Angle\down & FG SSIM\up\\\midrule
\multicolumn{5}{@{}l}{\textit{Reference editing: eight scenes}}\\\midrule
DiTFlow & 16.22 & 26.992 & 39.35 & 0.2765\\
HALO + DIFT & 21.54 & 21.559 & 29.59 & 0.3056\\
DiffTrack CAG & 43.39 & 6.941 & 13.93 & 0.5025\\
\midrule
ST-Lens (ours) & \textbf{77.66} & \textbf{2.781} & \textbf{5.40} & \textbf{0.7244}\\
\midrule
\multicolumn{5}{@{}l}{\textit{Natural-scene extension: three completed scenes}}\\\midrule
DiTFlow & 26.35 & 9.062 & 49.82 & 0.3793\\
HALO + DIFT & 18.77 & 10.923 & 30.51 & 0.4012\\
DiffTrack CAG & 44.74 & 2.399 & 6.93 & 0.5332\\
\midrule
ST-Lens (ours) & \textbf{96.42} & \textbf{0.325} & \textbf{1.92} & \textbf{0.7424}\\\bottomrule\end{tabular}\end{table*}

\subsubsection{Additional natural-scene edits}
A completed three-scene cohort adds a 64-pixel left shift for a goat, temporal reversal for cows, and a 48-pixel right shift for pigs. The same references and controller settings are used across all four methods. These three scenes form a separate macro-average, with 12 completed outputs, and are not pooled with the original eight-scene cohort.

ST-Lens reaches 96.42\% Joint AP, vector error 0.325, direction error 1.92 degrees, and foreground SSIM 0.7424. CAG gives 44.74\%, 2.399, 6.93 degrees, and 0.5332. The ST-Lens advantage holds on all four outcomes in each scene. Pig-group translation reaches 100\% Joint AP with vector error 0.081 and foreground SSIM 0.9014. The additional panels show the corresponding effects: the goat is relocated with its coat structure retained, the cow follows the reversed order, and the pig group follows the right-shifted reference with coherent body contours. Shared red-box crops expose these subject details across methods.
\subsection{Geometric editing on FiVE synthetic videos}
\label{app:five}
ST-Lens transfers the same response-guided writing interface to six FiVE synthetic scenes: bicycle, rabbit, hawk, cat, bus, and motorcycle. FiVE supplies public frames and masks~\cite{five2025}; the six scenes are IDs 0075--0080 selected in source order before generation. Alternating cases receive a delayed 64-pixel rightward translation or foreground temporal reversal. These custom geometric requests test spatial placement and temporal order. The official FiVE tasks evaluate semantic changes and use a separate evaluation protocol.

\paragraph{Shared inputs and output stage.}
All four deployed Hunyuan adapters receive the same source, constructed target, prompts, and masks. Generation uses FP32, 21 frames at $640\times384$, 12 UniPC steps, CFG 3, initial noise 0.5, and seed 42. Source-only LaMa reconstruction uses 12-pixel mask dilation. ST-Lens, DiTFlow, and HALO initialize from the source; the CAG interface initializes from the target reference. Shared latent anchoring outside the source/target union remains active. We evaluate the decoded RGB before exterior-background pasting, so the reported background error is not forced to zero by that final operation.

\paragraph{Appearance and motion.}
The aggregate includes all 24 outputs, with four methods evaluated on each of the six scenes. ST-Lens improves foreground SSIM from 0.5804 for CAG to 0.7842 and reduces foreground MAE from 0.0702 to 0.0444. The paired SSIM difference is 0.2037, with a 95\% video-bootstrap interval of $[0.1900,0.2167]$. Reference-flow discrepancy decreases from 5.3923 to 3.8850; the paired reduction is 1.5073 with interval $[0.7893,2.5316]$. These intervals use 10,000 video resamples and are descriptive per-metric intervals for six development scenes. ST-Lens has the best value among the four adapters on all four reported outcomes in each of the six cases. Its mean background MAE improvement over DiTFlow is 0.00047 in RGB units; the larger separation concerns the edited foreground.

Reference-flow discrepancy compares independently estimated DIS flow in the output and target after normalization to $256\times256$. It measures agreement with the constructed target motion. It is distinct from ground-truth point-tracking error and from a human judgment of edit success. The full raw-output panels preserve texture and motion details for inspection.

\subsection{Readout on natural motion and object manipulation}
All eight configurations are evaluated on common cohorts with native Hunyuan features. The layer mapping and the paired alignment tests are specified in Section~\ref{app:hunyuan}. Bold marks the measured optimum within each table.
\begin{table*}[t]
\centering

\centering\footnotesize\renewcommand{\arraystretch}{.92}\captionsetup{skip=3pt}
\caption{Hunyuan / DAVIS: feature readout.}
\label{tab:hy_davis}
\setlength{\tabcolsep}{5pt}
\begin{tabular*}{\textwidth}{@{\extracolsep{\fill}}lrrrrrr@{}}
\toprule
Method & Position AP\up & Joint AP\up & Moving Joint\up & Vector EPE\down & Angle\down & Speed error\down\\\midrule
DiTFlow QK/AMF & 24.80 & 18.56 & 16.95 & 29.07 & 58.01 & 0.328\\
HALO + DIFT & 33.04 & 24.91 & 23.05 & 18.67 & 46.01 & 0.278\\
DiffTrack / common decoder & 32.76 & 25.84 & 25.04 & 25.25 & 39.94 & 0.248\\
DiffTrack / tuned decoder & 29.16 & 23.21 & 22.34 & 21.39 & 39.78 & 0.257\\
QK/AMF / common decoder & 26.54 & 20.52 & 19.57 & 28.36 & 49.19 & 0.285\\
QK/AMF / descriptor context & 30.80 & 23.61 & 21.46 & 18.33 & 40.82 & 0.283\\
DiffTrack / descriptor context & 26.75 & 19.94 & 17.57 & 20.45 & 46.32 & 0.300\\
\midrule
ST-Lens (ours) & \textbf{39.02} & \textbf{28.94} & \textbf{26.70} & \textbf{14.39} & \textbf{31.18} & \textbf{0.233}\\
\bottomrule\end{tabular*}
\par\smallskip\raggedright\footnotesize Completed: 30 source videos, 21 input frames, six evaluated times, up to six first-frame queries. AP is in percent; distances and direction use normalized isotropic coordinates.

\par\vspace{5pt}

\end{table*}

\begin{table*}[t]
\centering

\centering\footnotesize\renewcommand{\arraystretch}{.92}\captionsetup{skip=3pt}
\caption{Hunyuan / RGB-Stacking: feature readout.}
\label{tab:matrix_hunyuan_rgb_stacking_readout}
\setlength{\tabcolsep}{5pt}
\begin{tabular*}{\textwidth}{@{\extracolsep{\fill}}lrrrrrr@{}}
\toprule
Method & Position AP\up & Joint AP\up & Moving Joint\up & Vector EPE\down & Angle\down & Speed error\down\\\midrule
DiTFlow QK/AMF & 18.77 & 11.24 & 8.14 & 33.14 & 94.51 & 0.459\\
HALO + DIFT & 40.83 & 33.02 & \textbf{23.84} & 15.24 & 57.87 & \textbf{0.338}\\
DiffTrack / common decoder & 22.09 & 14.08 & 11.51 & 29.77 & 79.19 & 0.348\\
DiffTrack / tuned decoder & 23.52 & 16.87 & 11.82 & 22.79 & 81.37 & 0.353\\
QK/AMF / common decoder & 18.23 & 11.13 & 9.15 & 32.67 & 85.35 & 0.393\\
QK/AMF / descriptor context & 53.16 & 45.16 & 23.08 & 10.60 & 60.62 & 0.359\\
DiffTrack / descriptor context & \textbf{62.81} & \textbf{56.97} & 21.18 & 9.51 & 64.28 & 0.426\\
\midrule
ST-Lens (ours) & 60.20 & 54.27 & 23.01 & \textbf{8.99} & \textbf{55.52} & 0.347\\
\bottomrule\end{tabular*}
\par\smallskip\raggedright\footnotesize Completed: 50 source videos, 21 input frames, six evaluated times, up to six first-frame queries. AP is in percent; distances and direction use normalized isotropic coordinates.

\par\vspace{5pt}

\end{table*}

On DAVIS, ST-Lens leads all six readout measures. On RGB-Stacking, it has the lowest vector and direction errors, while descriptor-context DiffTrack has higher position and Joint AP. The paired alignment ablations identify the benefit of the response map without assuming a uniform ranking across tasks.

\subsection{New natural-scene comparisons on Hunyuan}
\label{app:hy_wild_visuals}
\noindent The original sequence and the common edit reference establish the requested change. DiTFlow, HALO, and CAG precede ST-Lens. All rows share frame indices and crop coordinates. The three scenes are the complete matched extension reported in Table~\ref{tab:hunyuanedit}.
\begin{figure*}[tp]
\centering
\includegraphics[width=\textwidth,height=.78\textheight,keepaspectratio]{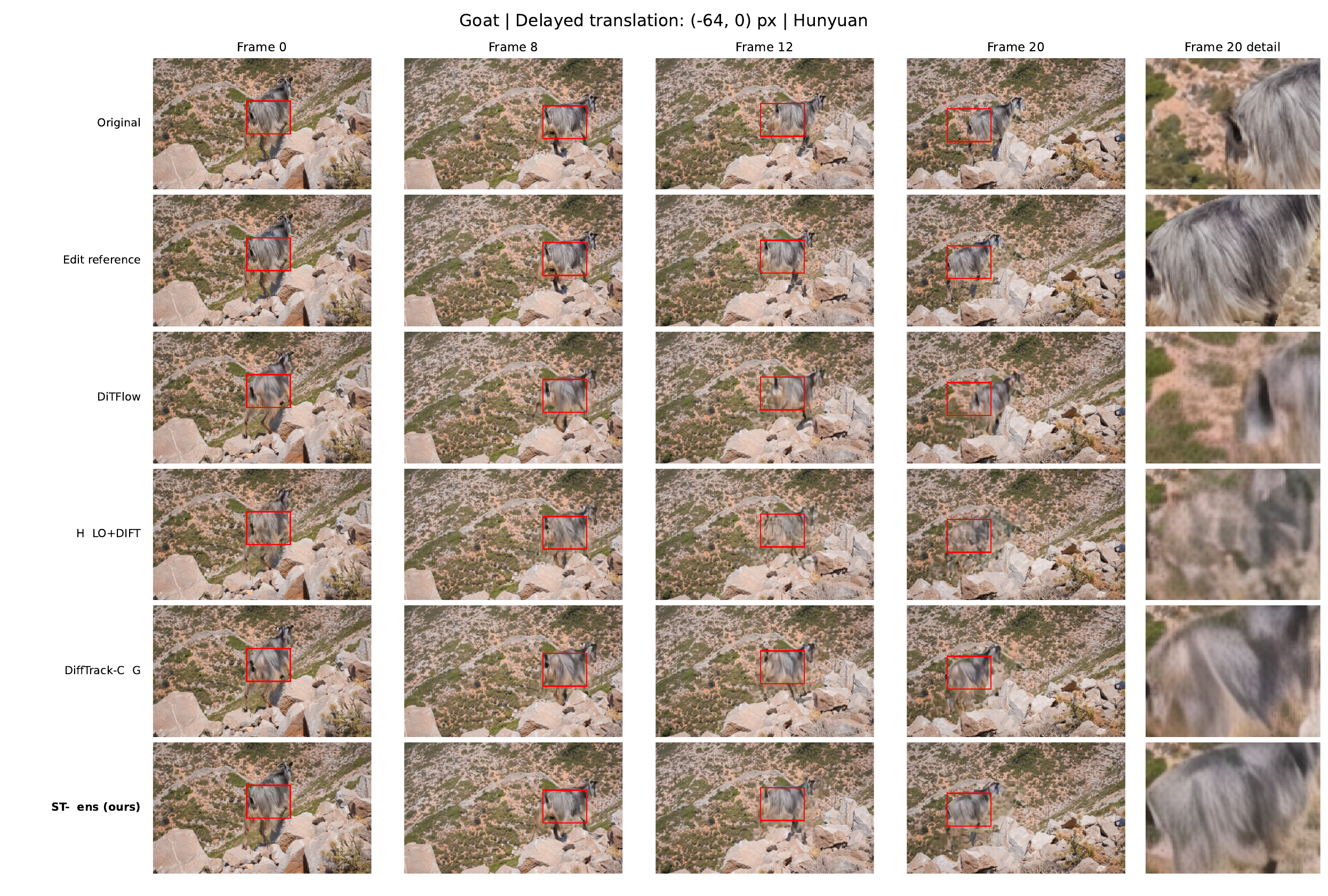}
\caption{\textbf{Goat: leftward relocation with retained coat structure.} ST-Lens follows the shifted reference while preserving a coherent body and hair pattern. Shared details expose the relationship between target placement and foreground appearance.}
\end{figure*}
\begin{figure*}[tp]
\centering
\includegraphics[width=\textwidth,height=.78\textheight,keepaspectratio]{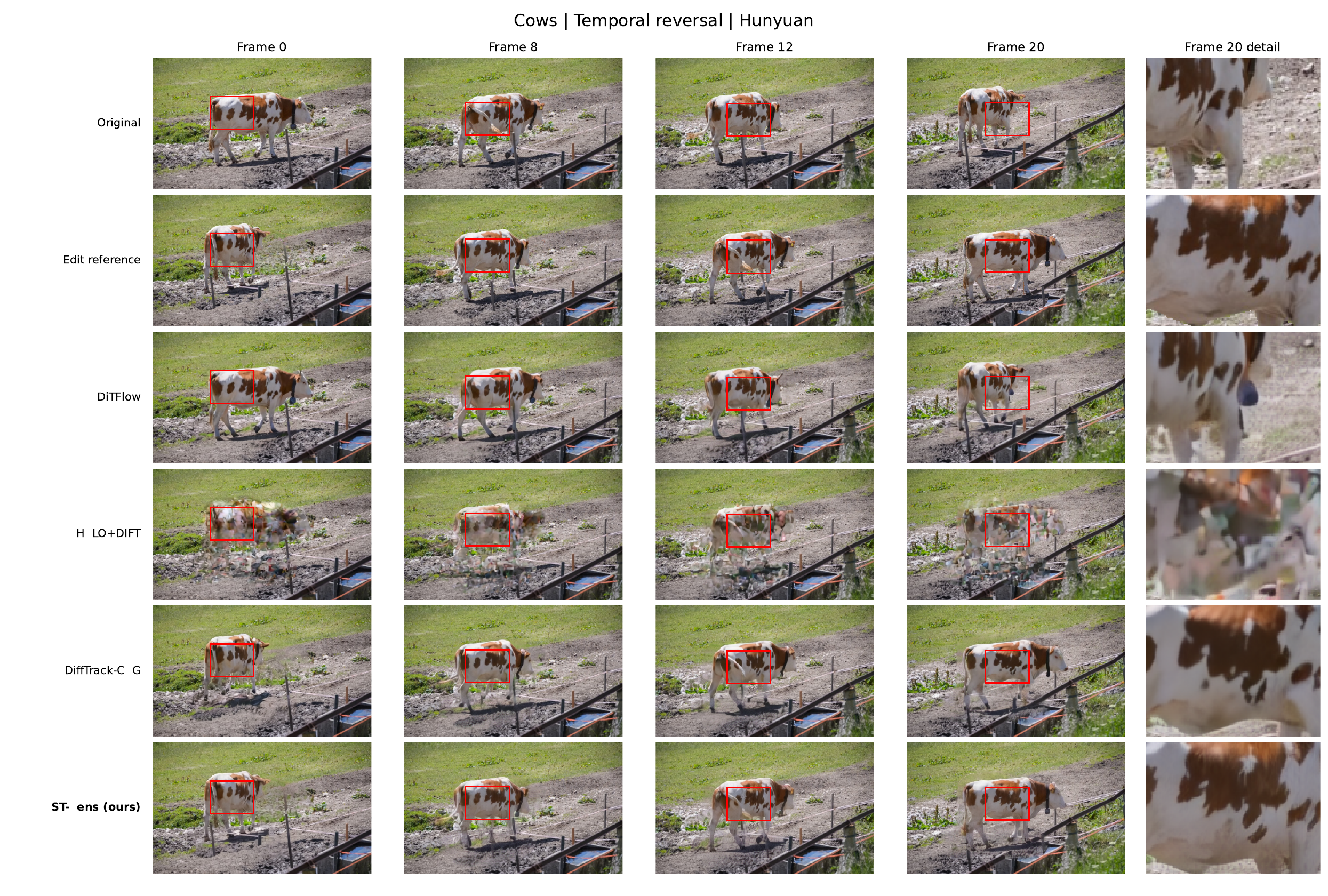}
\caption{\textbf{Cows: temporal reversal with retained body markings.} The reference row reverses temporal order. ST-Lens follows that ordering and preserves the coat pattern and leg structure visible in the common crops.}
\end{figure*}

\begin{figure*}[tp]
\centering
\includegraphics[width=\textwidth,height=.78\textheight,keepaspectratio]{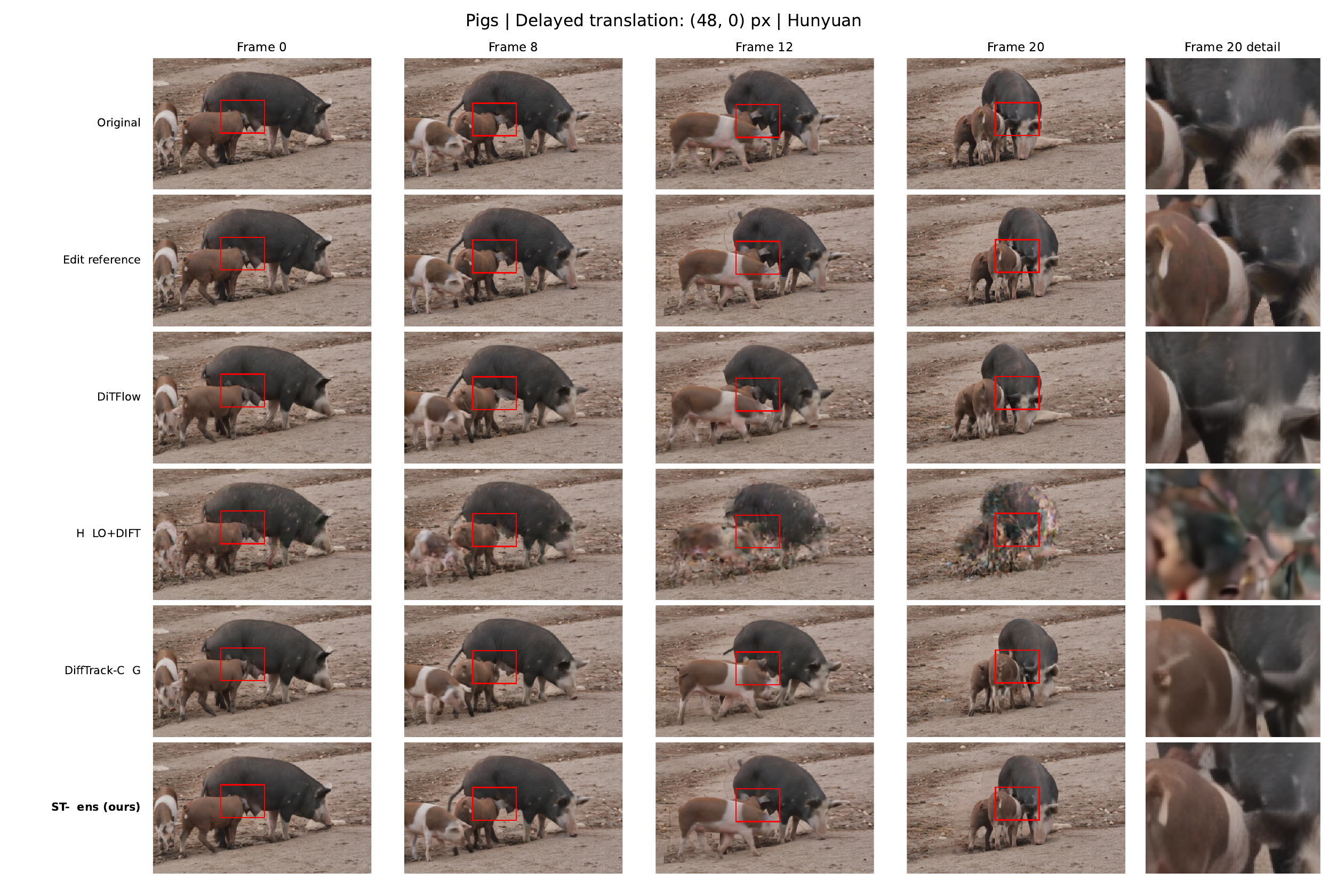}
\caption{\textbf{Pig group: rightward relocation with coherent subject structure.} The complete sequence and fixed-coordinate detail crop expose both the requested shift and the relationship between neighboring pigs. ST-Lens follows the edit reference while retaining body contours and texture.}
\end{figure*}
\begin{table*}[t]
\centering
\centering\centering\small
\caption{\textbf{The three new Hunyuan cases.} Each cell gives Joint AP (percent) / foreground SSIM. Every completed matched scene is retained. The method order matches the qualitative figures.}
\begin{tabular}{@{}lrrrr@{}}\toprule
Scene / request & DiTFlow & HALO & CAG & ST-Lens (ours)\\\midrule
Cows / reversal & 2.08 / 0.2642 & 0.00 / 0.3220 & 38.75 / 0.5680 & \textbf{91.67 / 0.7981}\\
Goat / left 64 px & 36.00 / 0.2304 & 36.80 / 0.2433 & 28.80 / 0.2896 & \textbf{97.60 / 0.5278}\\
Pigs / right 48 px & 40.95 / 0.6434 & 19.52 / 0.6383 & 66.67 / 0.7419 & \textbf{100.00 / 0.9014}\\\bottomrule\end{tabular}
\end{table*}

\subsection{Raw-output FiVE qualitative comparisons}
The six registered cases are shown in full. Columns use frames 0, 8, 12, and 20; reference, baseline, and ST-Lens rows use the same crop coordinates. Red boxes identify the same subject region for all methods. Raw RGB outputs are shown before exterior-background pasting. The constructed reference specifies the request and is not a generated method result.
\begin{figure*}[tp]
\centering\centering
\includegraphics[width=\textwidth,height=.78\textheight,keepaspectratio]{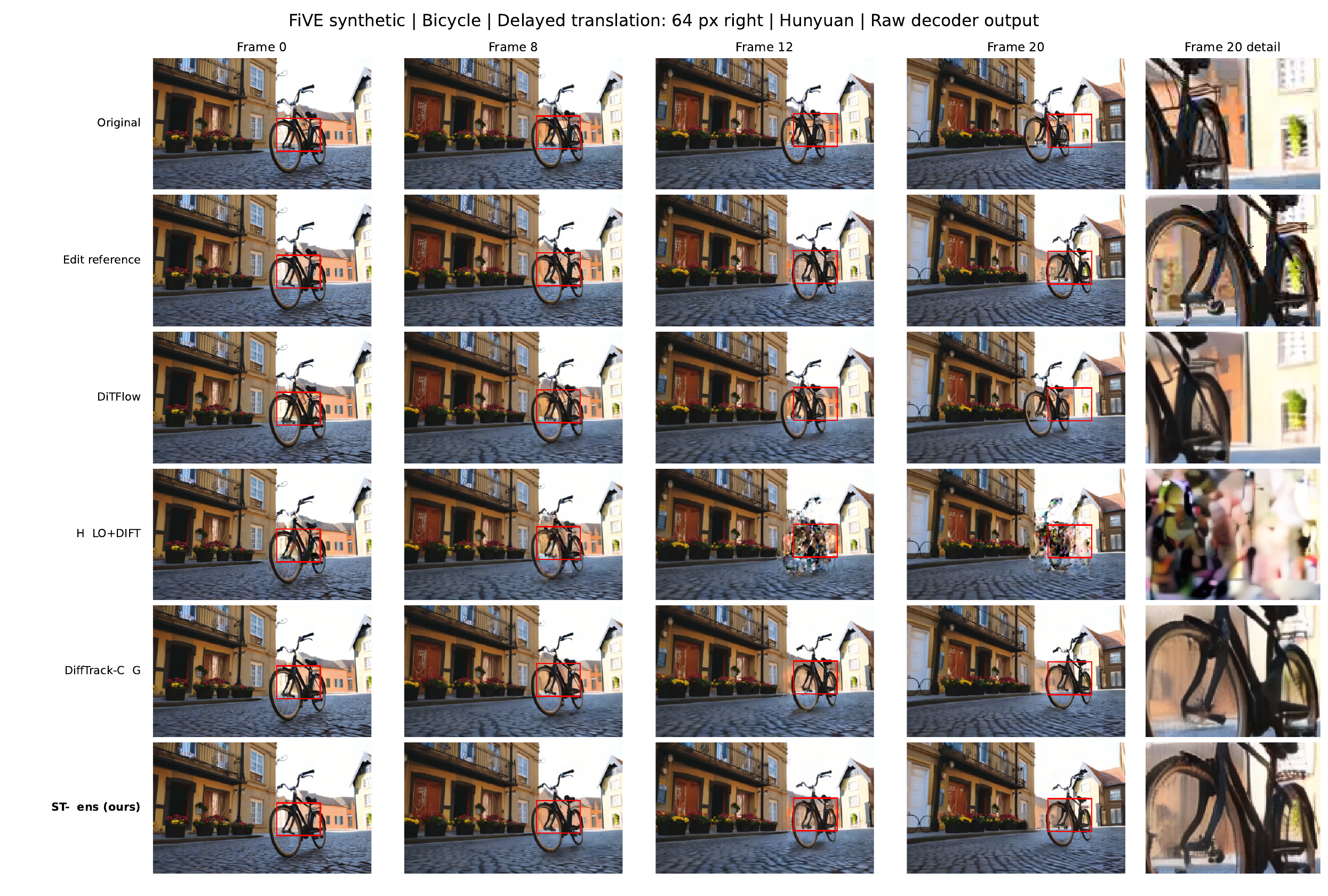}
\caption{\textbf{Bicycle: delayed rightward translation.} ST-Lens follows the displacement while retaining the rider and bicycle outline.}
\end{figure*}
\begin{figure*}[tp]
\centering\centering
\includegraphics[width=\textwidth,height=.78\textheight,keepaspectratio]{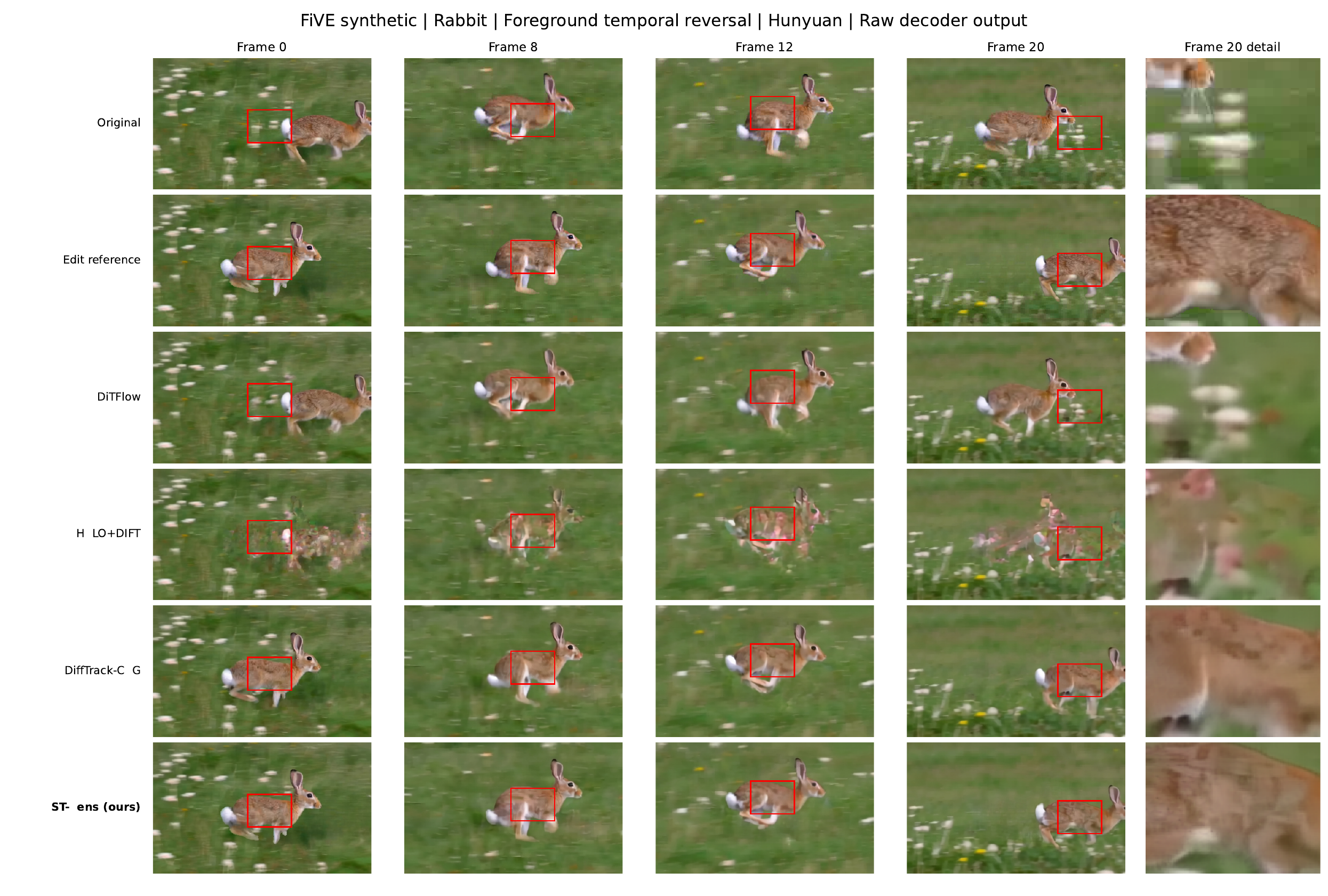}
\caption{\textbf{Rabbit: foreground temporal reversal.} The reference establishes reversed temporal order; the detail crops expose fur and ear structure.}
\end{figure*}

\begin{figure*}[tp]
\centering\centering
\includegraphics[width=\textwidth,height=.78\textheight,keepaspectratio]{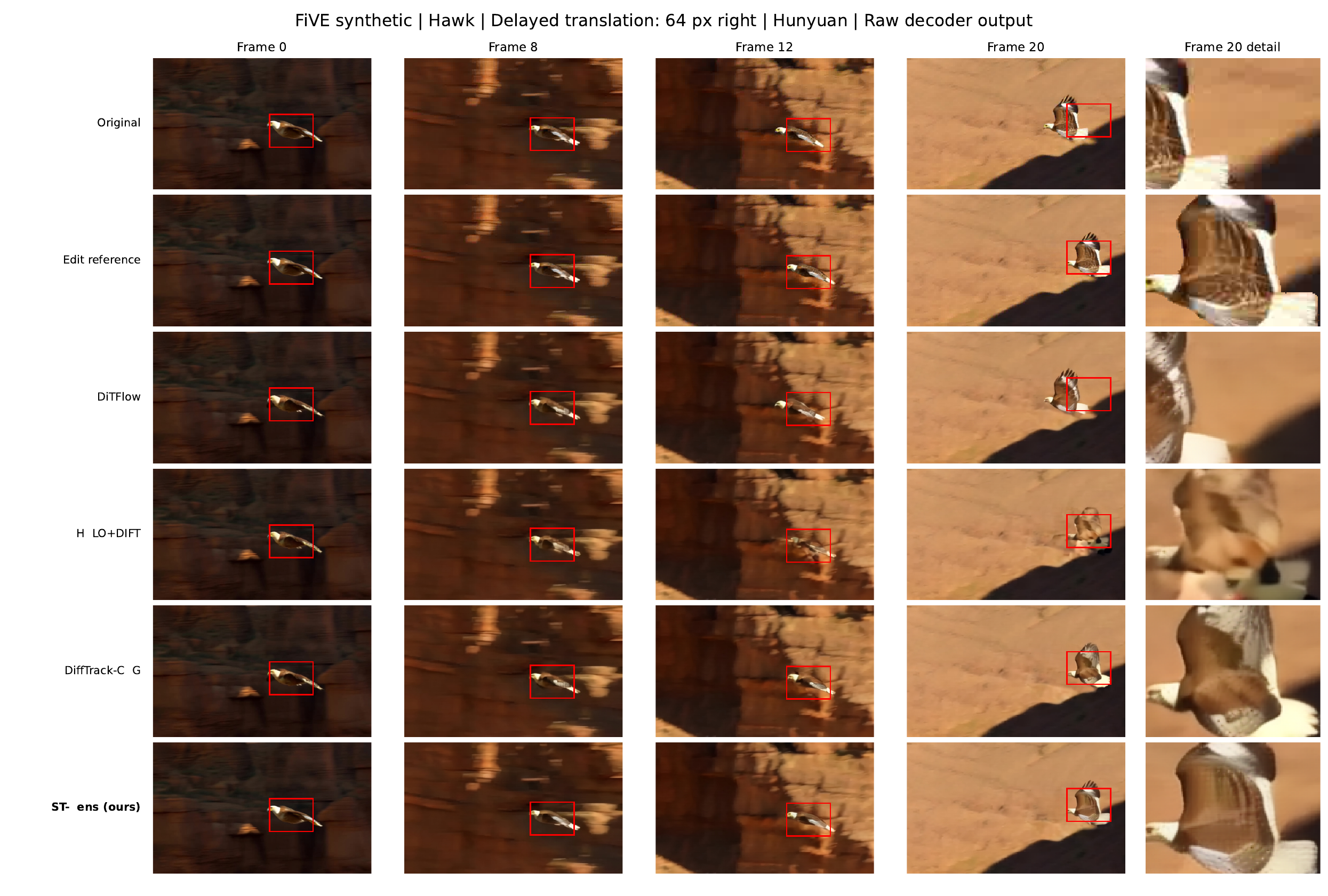}
\caption{\textbf{Hawk: delayed rightward translation.} Shared crops expose wing and head structure under relocation, including the remaining texture smoothing.}
\end{figure*}
\begin{figure*}[tp]
\centering\centering
\includegraphics[width=\textwidth,height=.78\textheight,keepaspectratio]{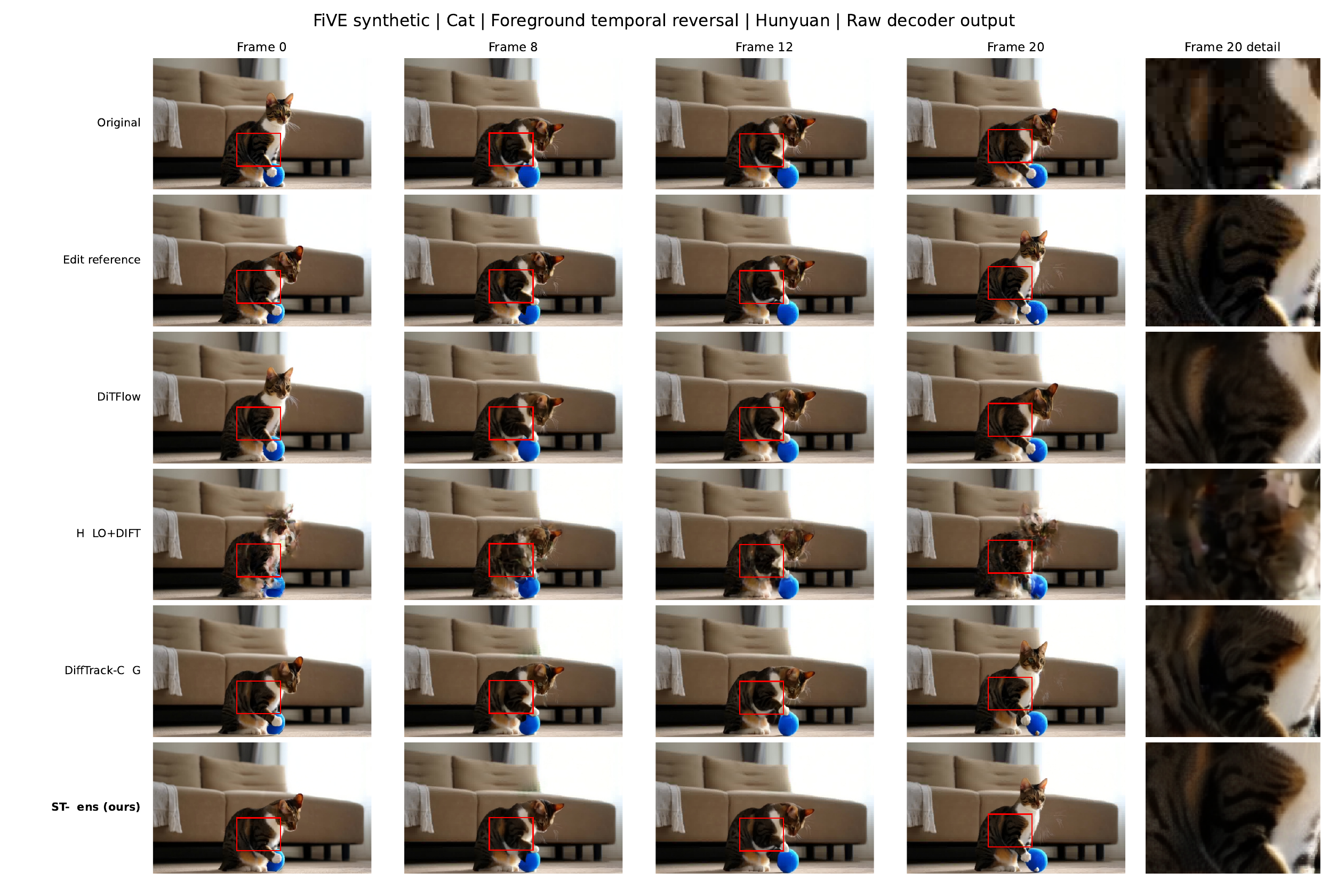}
\caption{\textbf{Cat: foreground temporal reversal.} Fixed frame indices expose temporal reordering and preservation of the face and body outline.}
\end{figure*}

\begin{figure*}[tp]
\centering\centering
\includegraphics[width=\textwidth,height=.78\textheight,keepaspectratio]{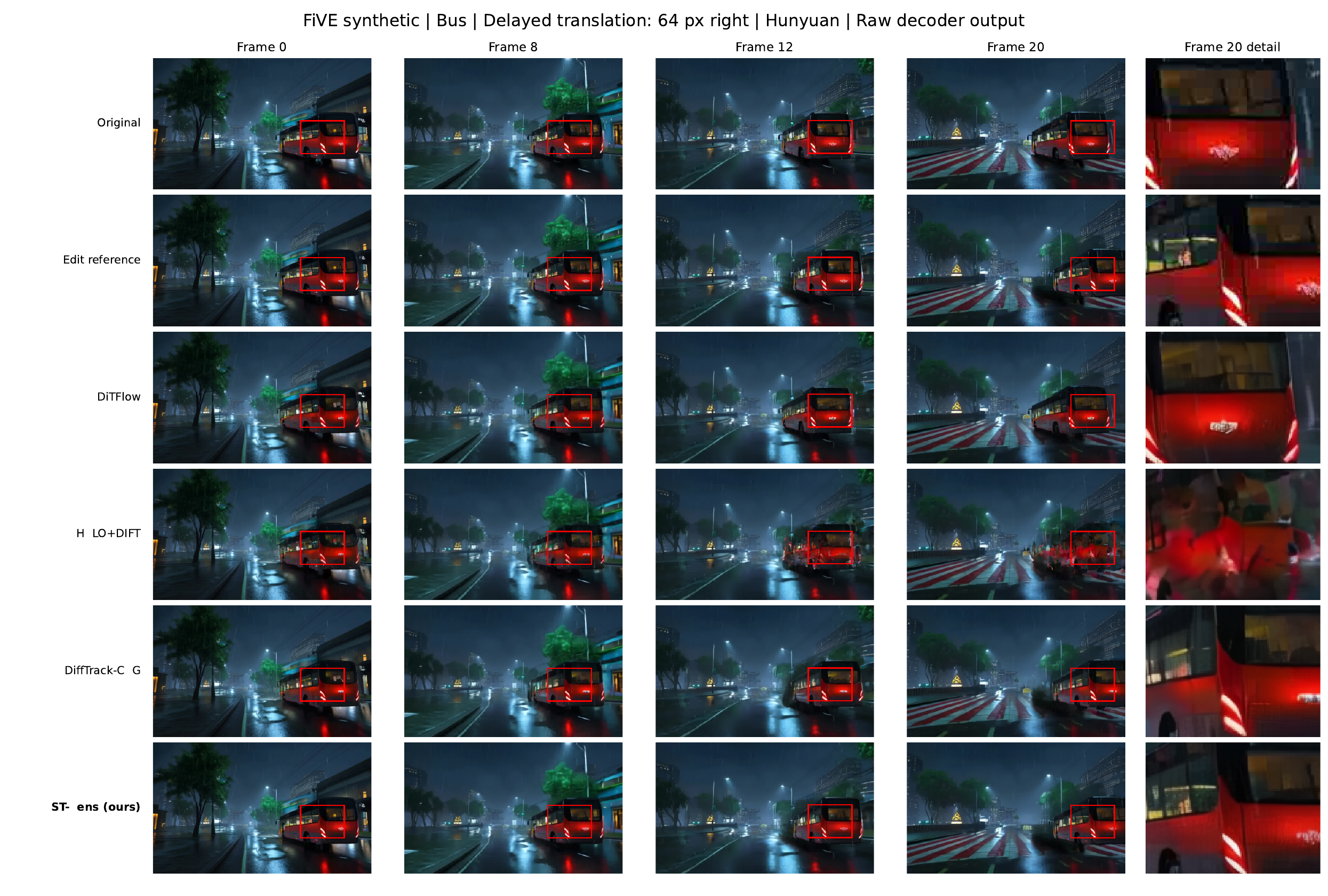}
\caption{\textbf{Bus: delayed rightward translation.} Windows and body edges provide a rigid-object appearance check under the requested displacement.}
\end{figure*}
\begin{figure*}[tp]
\centering\centering
\includegraphics[width=\textwidth,height=.78\textheight,keepaspectratio]{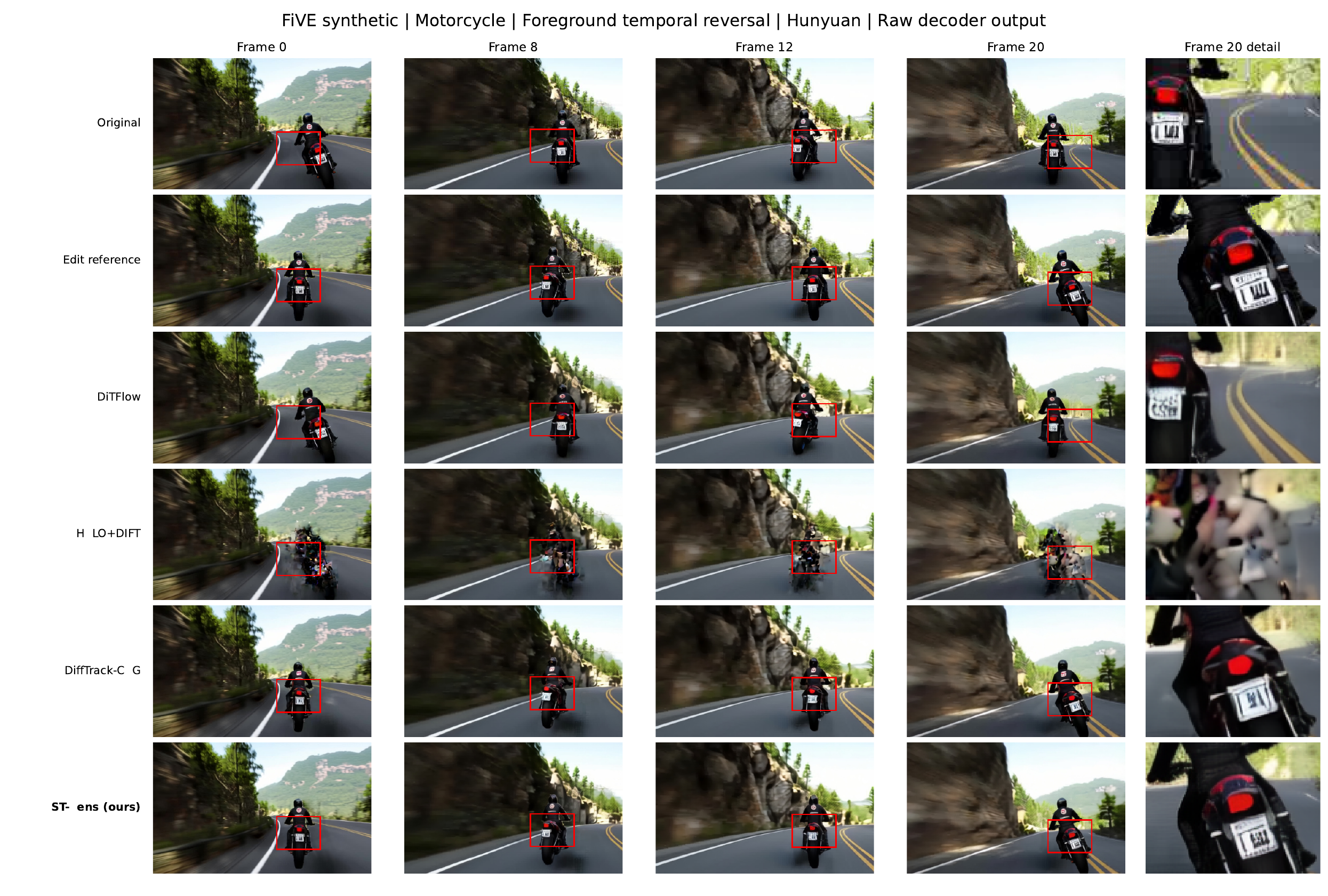}
\caption{\textbf{Motorcycle: foreground temporal reversal.} Rider and wheel details allow the temporal request and subject structure to be inspected together.}
\end{figure*}

\end{document}